\ifdefined\pdftexversion\pdfoutput=1\fi
\documentclass[11pt]{article}
\usepackage[T1]{fontenc}
\usepackage[utf8]{inputenc}
\usepackage{lmodern}
\usepackage[a4paper,margin=1in]{geometry}
\usepackage{amsmath,amssymb}
\usepackage{booktabs}
\usepackage{longtable}
\usepackage{float}
\usepackage{graphicx}
\usepackage{microtype}
\usepackage{tikz}
\usetikzlibrary{arrows.meta,positioning}
\usepackage[numbers,sort&compress]{natbib}
\usepackage[colorlinks=true,linkcolor=black,citecolor=black,urlcolor=black]{hyperref}
\usepackage{caption}
\usepackage{verbatim}
\newcommand{\betaLayers}{0.84, 0.87, 0.85, 0.78}
\newcommand{\binCost}{0.138}

\newcommand{\binTest}{2.496}

\newcommand{\bpbStream}{2.682}
\newcommand{\bpbWindowed}{2.645}

\newcommand{\compFast}{9.6}
\newcommand{\compFirst}{5}
\newcommand{\compPlain}{23.1}
\newcommand{\compRatio}{2.4}

\newcommand{\leakyCost}{0.121}

\newcommand{\leakyTest}{2.479}

\newcommand{\loopTrainCpu}{71}
\newcommand{\loopTrainGpu}{16}

\newcommand{\lstmOneByte}{0.04}

\newcommand{\lstmStepCpu}{46}

\newcommand{\nanoLatFirst}{1.24}
\newcommand{\nanoLatLast}{1.26}
\newcommand{\nanoStateLastKb}{803}

\newcommand{\ntMinusGru}{0.108}

\newcommand{\ntMinusLstm}{0.098}
\newcommand{\ntMinusSilu}{0.291}
\newcommand{\ntMinusTf}{0.175}
\newcommand{\ntOneByte}{0.33}
\newcommand{\ntParams}{414{,}436}
\newcommand{\ntStepCpu}{484}

\newcommand{\ntTest}{2.650}
\newcommand{\ntTestStd}{0.034}

\newcommand{\opsAcc}{8{,}697}
\newcommand{\opsAccRange}{5{,}156 to 14{,}504}
\newcommand{\opsOther}{55{,}296}
\newcommand{\opsProj}{39{,}936}
\newcommand{\opsShare}{42}
\newcommand{\picoLatFirst}{0.34}
\newcommand{\picoLatLast}{0.33}

\newcommand{\scanDiff}{3.8\times10^{-6}}
\newcommand{\scanLongRatioCpu}{0.9}
\newcommand{\scanLongRatioGpu}{8.2}
\newcommand{\scanScale}{39.7}
\newcommand{\scanTrainCpu}{57}
\newcommand{\scanTrainGpu}{28}

\newcommand{\silentTotal}{6}
\newcommand{\siluBelowTf}{0.116}

\newcommand{\siluStepCpu}{383}
\newcommand{\siluTest}{2.358}
\newcommand{\siluTestStd}{0.013}

\newcommand{\spikeLayers}{0.21, 0.13, 0.17, 0.36}
\newcommand{\spikeMean}{0.22}
\newcommand{\spikeSeedsMean}{0.22, 0.19, 0.25, 0.23, 0.22}
\newcommand{\stateFloats}{6{,}912}
\newcommand{\stateKb}{27.0}

\newcommand{\streamLen}{4{,}096}
\newcommand{\streamLogitScale}{26.2}

\newcommand{\streamWorst}{1.7\times10^{-5}}
\newcommand{\testBytes}{55{,}680}

\newcommand{\tfStepCpu}{35}
\newcommand{\tfTest}{2.474}
\newcommand{\tfTestStd}{0.064}

\newcommand{\torchVersion}{2.8.0}

\newcommand{\belowTfLibspread}{0.081}

\newcommand{\betahalfLabStd}{0.027}
\newcommand{\betahalfLabTest}{2.395}

\newcommand{\closedLibspread}{88}

\newcommand{\depthSharpB}{2.319}

\newcommand{\depthSharpD}{2.413}
\newcommand{\depthSharpF}{2.528}

\newcommand{\gapDefault}{0.291}

\newcommand{\gapLibspread}{0.035}

\newcommand{\gapSpread}{0.049}

\newcommand{\gpuRepeatHi}{2.115}
\newcommand{\gpuRepeatLo}{2.108}

\newcommand{\gradGrowInitRect}{1.8}
\newcommand{\gradGrowInitSharp}{23}

\newcommand{\gradShareRelRect}{62}
\newcommand{\gradShareRelSharp}{92}

\newcommand{\labRuns}{222}
\newcommand{\labVariants}{84}

\newcommand{\librectLabStd}{0.012}
\newcommand{\librectLabTest}{2.446}

\newcommand{\libspreadLabHi}{2.407}
\newcommand{\libspreadLabLo}{2.376}

\newcommand{\libspreadLabStd}{0.012}
\newcommand{\libspreadLabTest}{2.393}

\newcommand{\potMedianRel}{5.0}

\newcommand{\potNearRel}{5}

\newcommand{\rectLabStd}{0.023}
\newcommand{\rectLabTest}{2.449}

\newcommand{\scrFastHalf}{2.207}
\newcommand{\scrFastQuarter}{2.211}
\newcommand{\scrLevB}{2.322}
\newcommand{\scrLevC}{2.380}
\newcommand{\scrLevG}{2.410}

\newcommand{\signedValGap}{0.02}

\newcommand{\siluwideLabStd}{0.023}
\newcommand{\siluwideLabTest}{2.334}

\newcommand{\spreadBetaMax}{0.96}
\newcommand{\spreadBetaMin}{0.03}
\newcommand{\spreadBetaQ}{0.38, 0.54, 0.65}

\newcommand{\spreadLabRate}{27}

\newcommand{\spreadLabStd}{0.010}
\newcommand{\spreadLabTest}{2.407}

\newcommand{\spreadOpsAcc}{10{,}839}

\newcommand{\spreadSlowWorse}{0.02}
\newcommand{\spreadSpikeLayers}{0.28, 0.28, 0.25, 0.27}
\newcommand{\spreadSpikeMean}{0.27}
\newcommand{\spreadsignedLabFresh}{2.372}

\newcommand{\spreadsignedLabRate}{75}

\newcommand{\spreadsignedLabStd}{0.024}
\newcommand{\spreadsignedLabTest}{2.371}

\newcommand{\surrFsDefault}{2.498}
\newcommand{\surrFsSharp}{2.567}
\newcommand{\surrFsWide}{2.243}
\newcommand{\surrRectBest}{2.235}

\newcommand{\thrfsLabFresh}{2.414}

\newcommand{\thrfsLabStd}{0.033}
\newcommand{\thrfsLabTest}{2.400}

\newcommand{\thrsignedLabStd}{0.025}
\newcommand{\thrsignedLabTest}{2.415}

\newcommand{\thrwideGap}{0.038}
\newcommand{\thrwideGapStd}{0.014}
\newcommand{\thrwideLabFresh}{2.372}

\newcommand{\thrwideLabRate}{14}

\newcommand{\thrwideLabStd}{0.017}
\newcommand{\thrwideLabTest}{2.372}

\newcommand{\thrwideParams}{412{,}996}

\newcommand{\enwClosed}{84}

\newcommand{\enwGapSpread}{0.062}

\newcommand{\enwRectTest}{2.557}

\newcommand{\enwRelMinusTf}{0.189}

\newcommand{\enwRelTest}{2.807}
\newcommand{\enwRuns}{78}

\newcommand{\enwSignedGain}{0.021}
\newcommand{\enwSignedGap}{0.041}

\newcommand{\enwSpreadHi}{2.490}
\newcommand{\enwSpreadLo}{2.476}

\newcommand{\enwSpreadStd}{0.006}
\newcommand{\enwSpreadTest}{2.482}
\newcommand{\enwSpreadTfSE}{11}
\newcommand{\enwTfDropAVal}{2.720}
\newcommand{\enwTfDropBVal}{2.920}
\newcommand{\enwTfHi}{2.656}
\newcommand{\enwTfLo}{2.582}
\newcommand{\enwTfMinusSpread}{0.136}
\newcommand{\enwTfStd}{0.028}
\newcommand{\enwTfTest}{2.618}
\newcommand{\enwTfValSeedZero}{2.508}
\newcommand{\enwThrWideGap}{0.028}
\newcommand{\enwThrWideGapStd}{0.012}

\newcommand{\enwThrWideRate}{14}
\newcommand{\enwThrWideStd}{0.015}
\newcommand{\enwThrWideTest}{2.432}
\newcommand{\shkTfDropAVal}{2.463}
\newcommand{\shkTfDropBVal}{2.710}
\newcommand{\shkTfValSeedZero}{2.238}

\newcommand{\R}{\mathbb{R}}
\newcommand{\code}[1]{\texttt{#1}}

\title{NeuraTensor: Binary Spikes as the Input of a Selective\\ State-Space Layer, and the Cost of a Narrow Surrogate Gradient}
\author{Peter Fulle\\[2pt] Neuramorphic, Inc.\\ \texttt{peter@neuramorphic.ai}}
\date{December 2026}

\begin{document}
\maketitle

\begin{abstract}
NeuraTensor is an open-source PyTorch library for sequence models in which a layer of leaky integrate-and-fire neurons feeds a selective state-space layer: the binary spike vector is the only input of that layer and also sets its step size and projections. We describe the block and its implementation and measure a \ntParams{}-parameter instance against an LSTM, a GRU and a Transformer of the same size on two byte-level corpora, with one training recipe and five seeds. As released (version 4.3.0), the spiking model is the worst of the group on Tiny Shakespeare, at \ntTest{}~$\pm$~\ntTestStd{} bits per byte against \tfTest{}~$\pm$~\tfTestStd{} for the Transformer, while the same block without spikes is the best, at \siluTest{}~$\pm$~\siluTestStd{}. A study of \labVariants{} variants of the neuron layer traces most of that gap to how the neurons are trained, not to the binary interface: the library's surrogate gradient is too narrow, and all neurons start with the same slow decay. With a rectangular surrogate and initial decays spread across the neurons, the same block with the same binary spikes reaches \libspreadLabTest{}~$\pm$~\libspreadLabStd{}. On a slice of enwik8, where nothing was tuned, the same two settings take it from \enwRelTest{} to \enwSpreadTest{}~$\pm$~\enwSpreadStd{}, against \enwTfTest{}~$\pm$~\enwTfStd{} for the Transformer. Both changes affect training only and are distributed as a patch. In an experimental variant, binary units without a membrane in a wider block come within 0.04 bits per byte of the same block without spikes on both corpora, with \thrwideLabRate{}\% of their outputs non-zero. We verify that streaming reproduces a full pass without a single differing spike, and report what does not favour the library: a training step about ten times slower than the baselines on a CPU, a parallel scan that does not beat a plain loop there, and a block without spikes that remains better on both corpora. The study is small in scale and makes no claim about large models, energy or neuromorphic hardware.

\end{abstract}

\section{Introduction}

A sequence model with a fixed-size recurrent state is convenient to deploy: it reads one token, updates its state, emits one prediction, and its memory does not grow with the length of the stream. Structured state-space models \citep{gu2022s4,smith2023s5} and their input-dependent variant, Mamba \citep{gu2023mamba}, brought this class of model close to Transformers \citep{vaswani2017attention} on language. Spiking neural networks \citep{maass1997} are a second family with per-step state, the membrane potential, and they are studied mostly because binary events map well to event-driven hardware. Several groups have recently combined the two \citep{shen2024spikingssms,bal2024pspikessm,zhong2024spikessm,huang2025spikingmamba,tang2026neuronspark}.

NeuraTensor is an open-source PyTorch library (Apache~2.0, version~4.3.0 at the time of writing \citep{neuratensor2026}) built around one such combination. This report documents what the library computes, how it computes it, and how a small instance behaves next to standard models of the same size. It makes four contributions.

\begin{enumerate}
\item \textbf{A block design.} A layer of leaky integrate-and-fire (LIF) neurons sits in front of a diagonal selective state-space layer. The binary spike vector is the \emph{only} input of the state-space layer: it is the signal written into the state and also the signal from which the step size and the input and output projections are computed. A real-valued branch gates the result (Section~\ref{sec:arch}).
\item \textbf{An implementation with no compiled extensions.} The state-space recurrence is solved exactly by a chunked parallel prefix scan with memory bounded by the chunk; the scan and the neurons stay in 32-bit floats inside mixed-precision models; and every layer exposes its state, so a sequence fed in pieces gives the same logits as one full pass up to rounding. We measure that agreement rather than assert it (Sections~\ref{sec:impl} and~\ref{sec:stream}).
\item \textbf{A controlled comparison at small scale.} On byte-level Tiny Shakespeare we train the smallest preset (\ntParams{} parameters) and an LSTM, a GRU and a Transformer of the same size with one recipe and five seeds. As released, the spiking model is the worst of the group, at \ntTest{} bits per byte against \tfTest{} for the Transformer, while the same block with the neurons replaced by a smooth activation is the best, at \siluTest{} (Section~\ref{sec:lm}).
\item \textbf{The cause of that gap, and a fix.} A study of \labVariants{} variants of the neuron layer shows that most of the gap comes from how the neurons are trained and not from the binary interface. The surrogate gradient of the library is too narrow, and its neurons all start with the same slow decay. With a wider surrogate and decays spread across the neurons, the same LIF block, emitting the same kind of binary spikes, reaches \libspreadLabTest{} bits per byte: at least level with the Transformer and \gapLibspread{} above the block without spikes, where the released settings were \gapDefault{} above it (Section~\ref{sec:surr}). On a second corpus on which nothing was tuned, a slice of enwik8, the same two settings take the model from \enwRelTest{} to \enwSpreadTest{} bits per byte, against \enwTfTest{} for the Transformer (Section~\ref{sec:enwik}). Both changes affect training only and are a few lines of code (Section~\ref{sec:patch}). Two further variants that exist only in an experimental file, signed spikes and a binary unit without a membrane in a wider block, come closer still to the block without spikes.
\end{enumerate}

The scope is deliberately narrow. The library is in beta and ships no pretrained weights. This report contains no large-scale results, no energy measurements and no results on neuromorphic hardware, and it makes no claim about any of them. All results are reported as measured, including the ones that do not favour the library: it trains several times slower than the baselines, and its parallel scan does not beat a plain loop on a CPU. The purpose of the report is to give users and reviewers of the code an accurate description, a reproducible baseline and one concrete correction.

\section{Background and related work}

\paragraph{Spiking neurons and surrogate gradients.} A discrete-time LIF neuron integrates its input into a membrane potential that leaks by a constant factor each step and emits a spike when the potential crosses a threshold \citep{maass1997}. The spike is a step function of the potential and has zero gradient almost everywhere, so networks of such neurons are trained by replacing the derivative of the step with a surrogate in the backward pass \citep{zenke2018superspike,neftci2019surrogate,eshraghian2023lessons}. Common choices are a fast sigmoid \citep{zenke2018superspike} and a rectangular window around the threshold \citep{wu2018stbp}; the latter is the straight-through estimator of binarised networks \citep{bengio2013ste,courbariaux2016bnn} applied to a membrane potential. \citet{zenke2021robustness} report that learning is robust to the shape of the surrogate and sensitive to its scale, which is what Section~\ref{sec:surr} finds for this architecture.

\paragraph{Selective state-space models.} A linear state-space layer maps an input sequence to an output sequence through a hidden state that follows a linear recurrence. S4 \citep{gu2022s4} made such layers trainable on long sequences using the HiPPO theory of online function approximation \citep{gu2020hippo}; S5 \citep{smith2023s5} showed that a diagonal recurrence computed with a parallel scan is enough. Mamba \citep{gu2023mamba} made the discretisation step and the input and output projections functions of the current input, which lets the layer choose what to store and what to ignore. NeuraTensor uses this selective, diagonal form.

\paragraph{Spiking models for sequences and language.} Spiking versions of the Transformer exist for vision \citep{zhou2023spikformer,yao2023spikedriven} and for language \citep{zhu2023spikegpt,xing2024spikelm}. Closer to this work are models that put spiking neurons into state-space layers: SpikingSSMs \citep{shen2024spikingssms}, P-SpikeSSM \citep{bal2024pspikessm} and SPikE-SSM \citep{zhong2024spikessm} target long-range benchmarks, while SpikingMamba \citep{huang2025spikingmamba} and NeuronSpark \citep{tang2026neuronspark} target language modelling at the scale of a billion parameters. A recurring difficulty in this line of work is that the reset of a spiking neuron makes its recurrence non-linear, so it cannot be computed with the parallel scan that makes state-space layers fast; parallel spiking neurons \citep{fang2023psn} remove the reset for that reason.

\paragraph{Position of this report.} We do not claim that combining spiking neurons with a selective state-space layer is new, and we do not compare against the models above: they were trained at scales and on benchmarks that we do not reproduce here. NeuraTensor keeps the ordinary LIF neuron with its reset and accepts a sequential loop for it, places the neurons \emph{before} the state-space layer rather than inside it, and puts its effort into the software: exactness of the scan, state handling, and deployment without a build step. The measurements in Section~\ref{sec:exp} quantify what the first two choices cost and what they give. The training rules examined in Section~\ref{sec:surr} are standard; what is reported there is how much they matter in this block.

\section{Architecture}
\label{sec:arch}

A NeuraTensor model is a token embedding, a stack of $L$ identical residual blocks, a final normalisation and a linear output layer whose weight is tied to the embedding. Larger presets insert a windowed attention layer after some blocks. Let $d$ be the model width, $d_i = e\,d$ the inner width of a block (the expansion factor $e$ is 2 in every preset) and $n$ the state size per channel.

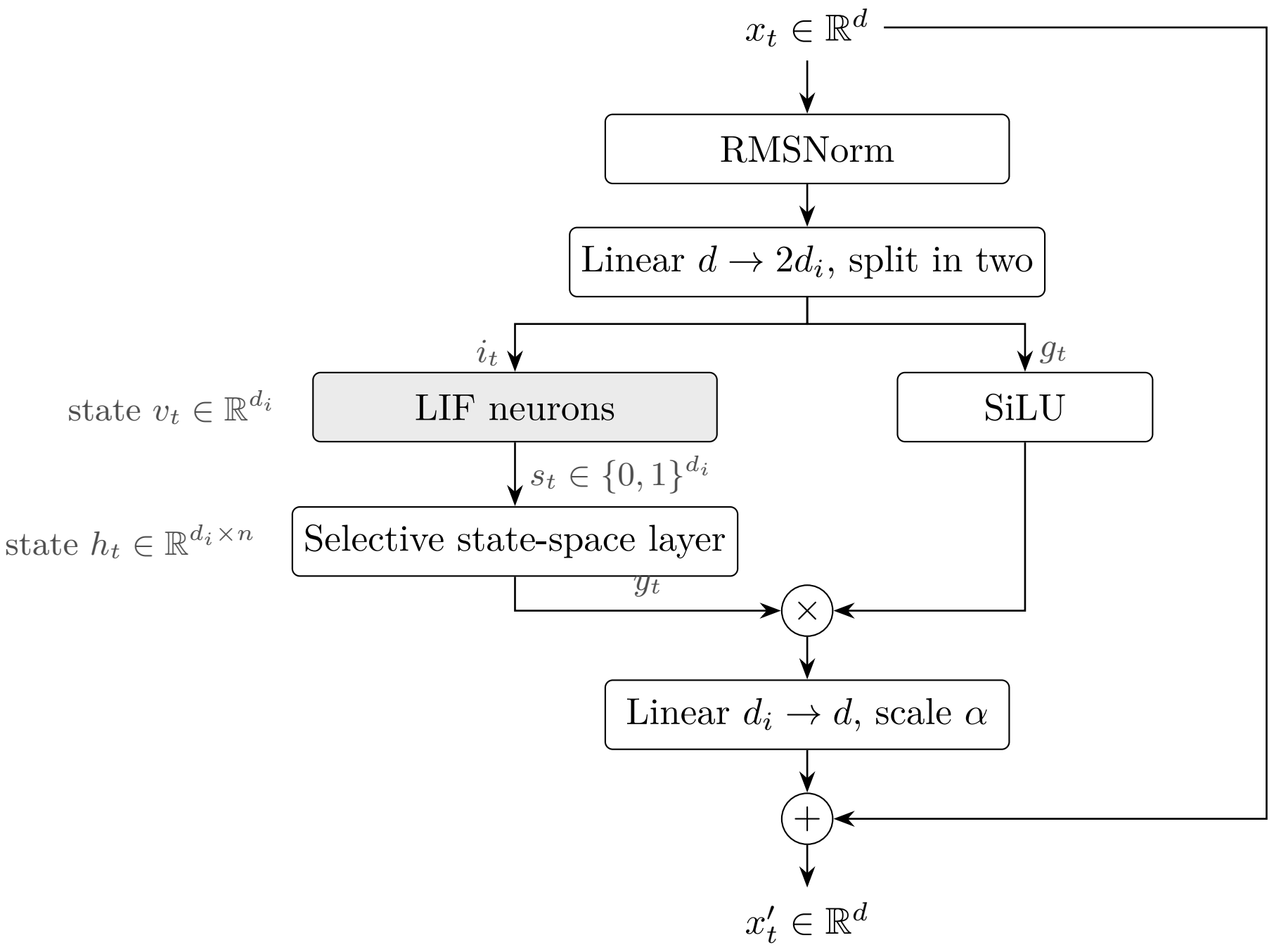
\begin{figure}[t]
\centering
\begin{tikzpicture}[font=\small,
  box/.style={draw, rounded corners=2pt, minimum height=6.5mm, minimum width=38mm, inner sep=3pt},
  spk/.style={box, fill=black!8},
  arr/.style={-{Stealth[length=2mm]}, line width=0.5pt},
  lab/.style={font=\footnotesize, text=black!70}]
\node (x) {$x_t \in \R^{d}$};
\node[box, below=5mm of x] (norm) {RMSNorm};
\node[box, below=4mm of norm] (inp) {Linear $d \rightarrow 2d_i$, split in two};
\node[spk, below left=7mm and -14mm of inp] (lif) {LIF neurons};
\node[box, below=6mm of lif] (ssm) {Selective state-space layer};
\node[box, below right=7mm and -14mm of inp, minimum width=24mm] (silu) {SiLU};
\node[draw, circle, inner sep=1.2pt, below=27mm of inp] (mul) {$\times$};
\node[box, below=4mm of mul] (outp) {Linear $d_i \rightarrow d$, scale $\alpha$};
\node[draw, circle, inner sep=1.2pt, below=4mm of outp] (add) {$+$};
\node[below=4mm of add] (y) {$x'_t \in \R^{d}$};
\draw[arr] (x) -- (norm);
\draw[arr] (norm) -- (inp);
\draw[arr] (inp.south) -- ++(0,-2.5mm) -| node[lab, pos=0.8, left] {$i_t$} (lif.north);
\draw[arr] (inp.south) -- ++(0,-2.5mm) -| node[lab, pos=0.8, right] {$g_t$} (silu.north);
\draw[arr] (lif) -- node[lab, right] {$s_t \in \{0,1\}^{d_i}$} (ssm);
\draw[arr] (ssm.south) |- node[lab, pos=0.75, above] {$y_t$} (mul.west);
\draw[arr] (silu.south) |- (mul.east);
\draw[arr] (mul) -- (outp);
\draw[arr] (outp) -- (add);
\draw[arr] (add) -- (y);
\draw[arr] (x.east) -- ++(36mm,0) |- (add.east);
\node[lab, left=2mm of lif] {state $v_t \in \R^{d_i}$};
\node[lab, left=2mm of ssm] {state $h_t \in \R^{d_i \times n}$};
\end{tikzpicture}
\caption{One NeuraTensor block. The shaded layer emits binary spikes; they are the only input of the state-space layer. The two quantities on the left are the whole recurrent state of the block.}
\label{fig:block}
\end{figure}

\subsection{The block}

Figure~\ref{fig:block} shows one block. Its input $x_t \in \R^{d}$ is normalised with RMSNorm \citep{zhang2019rmsnorm} and projected to two vectors of width $d_i$, a current $i_t$ for the neurons and a gate $g_t$:
\begin{equation}
[\,i_t,\; g_t\,] = W_{\mathrm{in}}\,\mathrm{RMSNorm}(x_t), \qquad W_{\mathrm{in}} \in \R^{2d_i \times d}.
\end{equation}

\paragraph{Spiking layer.} Each of the $d_i$ neurons keeps a membrane potential. With $v^{+}$ denoting the potential after reset,
\begin{align}
v_t &= \beta \odot v^{+}_{t-1} + i_t, \label{eq:lif1}\\
s_t &= \mathbf{1}[\,v_t \ge \theta\,], \label{eq:lif2}\\
v^{+}_t &= v_t - \theta\, s_t. \label{eq:lif3}
\end{align}
The decay $\beta = \sigma(b) \in (0,1)^{d_i}$ is learned per neuron and initialised to $0.9$; the threshold $\theta$ is fixed at $1$. The reset in~\eqref{eq:lif3} subtracts the threshold instead of zeroing the potential, so charge above the threshold carries over to the next step. In the backward pass the derivative of the step in~\eqref{eq:lif2} is replaced by the fast-sigmoid surrogate of SuperSpike \citep{zenke2018superspike},
\begin{equation}
\frac{\partial s_t}{\partial v_t} \;\approx\; \frac{k}{\left(1 + k\,|v_t - \theta|\right)^{2}}, \qquad k = 10,
\end{equation}
and no gradient is sent through the reset term of~\eqref{eq:lif3}. In version 4.3.0 the sharpness $k$ is a constructor argument of the neuron layer that the model configuration does not pass on, so every model built from a preset or a configuration uses $k=10$. Section~\ref{sec:surr} shows that this value is the main reason the released model trains poorly.

\paragraph{Selective state-space layer.} The spikes $s_t \in \{0,1\}^{d_i}$ drive $d_i$ independent channels, each with a state of size $n$. The step size and both projections are computed from the spikes themselves:
\begin{equation}
\Delta_t = \mathrm{softplus}(W_{\Delta} s_t + b_{\Delta}) \in \R^{d_i}, \qquad
B_t = W_B s_t \in \R^{n}, \qquad
C_t = W_C s_t \in \R^{n}.
\end{equation}
The continuous-time transition is diagonal and negative, $A = -\exp(\Lambda)$ with $\Lambda \in \R^{d_i \times n}$ learned, and is discretised with a zero-order hold. For channel $c$ and state component $j$,
\begin{align}
\bar a_{t,c,j} &= \exp(\Delta_{t,c}\, A_{c,j}), \\
h_{t,c,j} &= \bar a_{t,c,j}\, h_{t-1,c,j} \;+\; \frac{\bar a_{t,c,j} - 1}{A_{c,j}}\; B_{t,j}\; s_{t,c}, \label{eq:ssm}\\
y_{t,c} &= \sum_{j=1}^{n} C_{t,j}\, h_{t,c,j} \;+\; D_c\, s_{t,c}.
\end{align}
$A$ is initialised with eigenvalues $-1, -2, \dots, -n$ in every channel, a diagonal initialisation inspired by HiPPO \citep{gu2020hippo}, so that the $n$ components of a channel start with different time constants. The bias $b_\Delta$ is set so that the initial step sizes are log-uniform in $[10^{-3}, 10^{-1}]$, and $D$ starts at one.

\paragraph{Gate and residual.} The output of the state-space layer is multiplied by the gate and projected back,
\begin{equation}
x'_t = x_t + \alpha\, W_{\mathrm{out}}\bigl(y_t \odot \mathrm{SiLU}(g_t)\bigr), \qquad W_{\mathrm{out}} \in \R^{d \times d_i},
\end{equation}
where $\alpha$ is a learned scalar initialised to $0.1$ so that a deep stack starts close to the identity.

\paragraph{What the binary input implies.} Three properties follow directly from~\eqref{eq:ssm}. First, the state of channel $c$ is written only at the steps where neuron $c$ fires; at the other steps it decays. Second, $W_\Delta s_t$, $W_B s_t$ and $W_C s_t$ are sums of the columns that correspond to the neurons that fired, with no multiplications by real values. Third, the block is not a spiking network in the strict sense: the gate $g_t$, the state $h_t$ and the residual stream are real-valued. Only the interface between the neurons and the state-space layer is binary. We state these as facts about the arithmetic; this report does not measure what they are worth in energy or speed on any hardware.

\paragraph{Parameters.} One block has
\begin{equation}
d \;+\; 2 d\, d_i \;+\; d_i\, d \;+\; d_i \;+\; 2 d_i n \;+\; (d_i^2 + d_i) \;+\; d_i n \;+\; d_i \;+\; 1
\end{equation}
parameters, in the order: normalisation, input projection, output projection, neuron decays, $W_B$ and $W_C$, $W_\Delta$ and its bias, $\Lambda$, $D$, and $\alpha$. The term $d_i^2$ of the step-size projection $W_\Delta$ dominates. In the smallest preset it accounts for 37{,}056 of the 97{,}441 parameters of a block, 38\%. Mamba uses a low-rank projection at this place \citep{gu2023mamba}; NeuraTensor uses a full matrix, so at a fixed parameter budget it spends a large share on the step size that could otherwise go to width or depth. Low-rank variants are among those screened in Section~\ref{sec:surr}; they made little difference at this scale.

\subsection{The model and its presets}

The blocks are stacked on a token embedding of width $d$ initialised from $\mathcal{N}(0, 0.02^2)$; the output layer shares that matrix. Presets other than the smallest add an attention layer after every $k$-th block. It is a pre-norm multi-head causal attention restricted to a window of $W$ tokens, with rotary position embeddings \citep{su2021roformer} and no feed-forward sublayer; its purpose is exact retrieval of recent tokens, which a compressed recurrent state does poorly. Table~\ref{tab:presets} lists the presets. Only the smallest one, \code{pico}, is evaluated in this report.

\begin{table}[t]
\centering\small
\begin{tabular}{lrrrrrr}
\toprule
Preset & $d$ & Blocks & $n$ & Attention layers & Window & Parameters (32k vocabulary) \\
\midrule
\code{pico}   &   96 &  4 &   8 & 0 & --  &     3{,}461{,}860 \\
\code{nano}   &  288 &  6 &  16 & 1 & 256 &    14{,}702{,}982 \\
\code{small}  &  640 & 12 &  32 & 2 & 256 &    74{,}439{,}052 \\
\code{medium} & 1152 & 20 &  64 & 4 & 512 &   332{,}532{,}884 \\
\code{large}  & 2048 & 28 & 128 & 4 & 512 & 1{,}351{,}501{,}852 \\
\bottomrule
\end{tabular}
\caption{Presets shipped with NeuraTensor 4.3.0. With a byte vocabulary of 256 symbols, \code{pico} has \ntParams{} parameters; that is the model used in Section~\ref{sec:exp}.}
\label{tab:presets}
\end{table}

\section{Implementation}
\label{sec:impl}

The library is plain PyTorch \citep{paszke2019pytorch}. It has no C++, CUDA or other compiled component, so the same wheel runs on CPUs, NVIDIA GPUs and Apple GPUs.

\subsection{An exact, chunked parallel scan}

Per channel and state component, equation~\eqref{eq:ssm} is a scalar affine recurrence $h_t = a_t h_{t-1} + b_t$ with $a_t \in (0,1]$. Composition of affine maps is associative, so all prefixes can be computed with a parallel prefix scan \citep{hillis1986data}: after round $r$, position $t$ holds the composition of the $2^r$ maps that end at $t$, and $\lceil \log_2 c \rceil$ rounds resolve $c$ steps. The library applies this scan to chunks of $c = 32$ steps and chains the chunks sequentially through the carried state. Appendix~\ref{app:scan} spells out the procedure. Three consequences matter in practice.

\begin{itemize}
\item \emph{Exactness.} The scan only multiplies decays in $(0,1]$ and adds. A common shortcut divides by a cumulative product of decays instead, which underflows on long sequences; the scan used here never divides by a quantity that can vanish. The library keeps a plain sequential loop as a reference implementation; on random inputs of length 200 the two agree to $\scanDiff$ for outputs of magnitude up to \scanScale{}.
\item \emph{Bounded memory.} Only one chunk of tensors of shape [batch, $c$, $d_i$, $n$] exists at a time, so inference memory does not grow with the sequence length times $d_i n$.
\item \emph{Cheap training memory.} During training each chunk is wrapped in activation checkpointing: only the chunk inputs and the carried state are stored, and the backward pass recomputes the inside of the chunk.
\end{itemize}

\subsection{The spiking layer is a sequential loop}

The reset in~\eqref{eq:lif3} makes the membrane recurrence non-linear: a spike at step $t$ changes the potential at every later step. It cannot be written as a prefix scan, and the library computes it with a loop over time whose body is a few element-wise operations. Outside of training an in-place path avoids any autograd bookkeeping. An earlier chunked variant of the loop gave no speedup and is deprecated. Section~\ref{sec:speed} measures what the loop costs: it is the smaller part of a training step, most of which goes to the scan.

\subsection{32-bit islands in mixed precision}

A threshold comparison and a long product of decays are both sensitive to rounding. The neuron loop and the scan therefore always run in 32-bit floats and return 32-bit states, whatever the precision of the surrounding model; the linear layers around them may run in \code{bfloat16}.

\subsection{Explicit streaming state}

The forward call takes and returns the state of every block:
\begin{center}
\code{logits, states, metrics = model(ids, states)}
\end{center}
For a block that state is the pair $(v_t, h_t)$ of Figure~\ref{fig:block}, $d_i + d_i n$ numbers; an attention layer adds the keys and values of its last $W-1$ tokens and a position counter. For \code{pico} the whole state is \stateFloats{} 32-bit floats (\stateKb{}~KiB) per stream, independent of how many tokens the stream has seen. Because the state is complete, cutting a sequence at any point and feeding the pieces in order computes the same function as one full pass. In floating point the two differ slightly, because the scan groups its operations by chunk; Section~\ref{sec:stream} measures the difference.

\subsection{Two training options added for this report}
\label{sec:patch}

The experiments of Section~\ref{sec:surr} led to two additions to the library, made in a copy of the 4.3.0 source that is distributed with this report as a patch. Both are fields of the model configuration and both leave the defaults as they were.
\begin{itemize}
\item \code{surrogate}, with \code{surrogate\_slope} and \code{surrogate\_width}. The value \code{"fast\_sigmoid"} is the existing behaviour, now with a sharpness that can be set. The value \code{"rectangular"} uses the derivative $1/(2w)$ for $|v_t - \theta| < w$ and zero elsewhere.
\item \code{beta\_init\_high}. When it is set, the initial decays of each layer are spaced evenly between \code{beta\_init} and \code{beta\_init\_high} across its neurons instead of all starting at \code{beta\_init}. They remain learned parameters.
\end{itemize}
Neither option changes what a trained model computes: the forward pass, the spikes, the state and the weight file format are the same, and a checkpoint trained with the new options loads in release 4.3.0 and gives identical logits there. The patch changes three source files and the version string and adds 135 lines, most of them argument plumbing, checks and documentation. With default options the modified library gives the same initial weights, logits and gradients as release 4.3.0, bit for bit, on the test included with the patch, and with the new options its gradients match those of the experimental file used for the search to within $10^{-7}$.

\subsection{Around the model}

Appendix~\ref{app:usage} shows the calls in a short listing. The library also contains a training loop, low-rank adapters \citep{hu2022lora}, weight files in the \code{safetensors} format, an inference engine with a benchmark method, a command-line tool and a small HTTP server with key-based access. The engine can wrap the model in \code{torch.compile}; on the CPU used here that reduced a 256-byte pass of the trained \code{pico} model from \compPlain{} to \compFast{}~ms (\compRatio{}$\times$) after a one-time compilation of about \compFirst{}~s.

\section{Experiments}
\label{sec:exp}

\subsection{Setup}

\paragraph{Data.} Tiny Shakespeare \citep{karpathy2015rnn} is 1{,}115{,}394 bytes of plain text. We split it by position into 90\% training, 5\% validation and 5\% test, and model it byte by byte (256 symbols, no tokeniser).

\paragraph{Models.} All models have between 410 and 415 thousand parameters, tie the output layer to the embedding and initialise the embedding in the same way. Three are standard baselines:
\begin{itemize}
\item \emph{LSTM} \citep{hochreiter1997lstm} with 2 layers of 152 units and \emph{GRU} \citep{cho2014gru} with 2 layers of 175 units.
\item \emph{Transformer} \citep{vaswani2017attention}: 4 pre-norm layers, width 88, 4 heads, feed-forward width 352, learned positions, no dropout.
\end{itemize}
The other four are the \code{pico} preset ($d=96$, 4 blocks, $d_i=192$, $n=8$, no attention) with four different layers between the input projection and the state-space layer. A LIF neuron does two things: it integrates its input over time with a leak, and it emits a binary value. The four variants switch each of the two on and off.
\begin{itemize}
\item \emph{NeuraTensor}: the LIF layer of equations~\eqref{eq:lif1}--\eqref{eq:lif3}. Memory and binary output.
\item \emph{Leaky, no threshold}: $v_t = \beta \odot v_{t-1} + i_t$ and $s_t = \mathrm{SiLU}(v_t)$, with the same learned decay and no reset. Memory, real-valued output.
\item \emph{Threshold, no memory}: $s_t = \mathbf{1}[\,i_t \ge \theta\,]$ with the same threshold and surrogate gradient. Binary output, no membrane.
\item \emph{No spikes}: $s_t = \mathrm{SiLU}(i_t)$. Neither.
\end{itemize}
Nothing else changes between the four; the two variants without a membrane have 768 fewer parameters, the learned decays.

\paragraph{Training.} Every model is trained with the same recipe: sequences of 128 bytes, batches of 32, AdamW \citep{loshchilov2019adamw} with $\beta_1=0.9$, $\beta_2=0.95$ and weight decay 0.01, 100 steps of linear warm-up followed by a cosine decay to zero, and gradient clipping at norm 1. The learning rate is the only quantity tuned per model, and it is selected at the full training length: seed~0 is trained for the 2{,}000 steps of a final run with each of four learning rates a factor of about three apart, and the rate with the lowest final validation loss is kept (Table~\ref{tab:sweep}). If the best rate is the smallest or the largest one tried, the next value outward is tried as well, so that the selected rate is always interior. Four more seeds are then trained at the selected rate, five in total. A run is 2{,}000 steps, about 8.2 million bytes or eight passes over the training split. This is a small budget and none of the models is trained to convergence. Appendix~\ref{app:hyper} lists every setting.

\paragraph{Evaluation.} Validation and test loss are computed on non-overlapping windows of 128 bytes, each starting from an empty state, and averaged over all positions. This is the same condition for every model and matches the training length, which the Transformer with learned positions cannot exceed. Losses are reported in bits per byte.

\paragraph{Hardware and software.} All training runs used 32-bit floats on rented NVIDIA GPUs (an RTX~4090 and an RTX~6000~Ada) with PyTorch~2.11. The device affects the losses only through rounding, but rounding is enough to make runs differ between GPU models: the one configuration that was trained on both reached validation losses of \gpuRepeatLo{} and \gpuRepeatHi{} bits per byte, a difference smaller than the spread between seeds. Time is a different matter, so every timing in this report, and every measurement of streaming, state and spikes, was taken separately on one laptop (Apple M5~Pro, 24~GB, PyTorch~\torchVersion{}), whose CPU and GPU are named where they are used.

\begin{table}[t]
\centering\small
\begin{tabular}{lcccccc}
\toprule
Model & $3\times10^{-4}$ & $10^{-3}$ & $3\times10^{-3}$ & $10^{-2}$ & $3\times10^{-2}$ & $10^{-1}$ \\
\midrule
NeuraTensor & -- & $2.750$ & $2.508$ & $\mathbf{2.473}$ & $2.639$ & -- \\
Leaky, no threshold & -- & $2.461$ & $2.244$ & $\mathbf{2.222}$ & $2.312$ & -- \\
Threshold, no memory & -- & $2.437$ & $\mathbf{2.257}$ & $2.285$ & $2.669$ & -- \\
No spikes & -- & $2.247$ & $2.120$ & $\mathbf{2.109}$ & $2.146$ & -- \\
LSTM & -- & -- & $2.734$ & $\mathbf{2.355}$ & $2.458$ & $2.618$ \\
GRU & -- & $2.916$ & $\mathbf{2.415}$ & $2.508$ & $3.353$ & $3.498$ \\
Transformer & $3.061$ & $2.491$ & $\mathbf{2.238}$ & $2.425$ & -- & -- \\
\bottomrule
\end{tabular}

\caption{Learning-rate selection: validation loss in bits per byte of seed~0 after the full 2{,}000 steps. A dash means the value was not tried. The value in bold is the rate used for all five seeds.}
\label{tab:sweep}
\end{table}

\subsection{Language modelling at equal size}
\label{sec:lm}

\begin{table}[t]
\centering\small
\begin{tabular}{lrccc}
\toprule
Model & Parameters & Learning rate & Validation & Test \\
\midrule
NeuraTensor (LIF: memory, binary) & 414,436 & $10^{-2}$ & $2.487 \pm 0.034$ & $2.650 \pm 0.034$ \\
\quad leaky, no threshold (memory, real) & 414,436 & $10^{-2}$ & $2.254 \pm 0.020$ & $2.479 \pm 0.030$ \\
\quad threshold, no memory (binary) & 413,668 & $3\times10^{-3}$ & $2.273 \pm 0.014$ & $2.496 \pm 0.021$ \\
\quad no spikes (neither) & 413,668 & $10^{-2}$ & $2.123 \pm 0.010$ & $\mathbf{2.358} \pm 0.013$ \\
\midrule
LSTM, 2 layers & 411,008 & $10^{-2}$ & $2.422 \pm 0.059$ & $2.552 \pm 0.045$ \\
GRU, 2 layers & 414,400 & $3\times10^{-3}$ & $2.418 \pm 0.013$ & $2.541 \pm 0.020$ \\
Transformer, 4 layers & 410,256 & $3\times10^{-3}$ & $2.314 \pm 0.070$ & $2.474 \pm 0.064$ \\
\bottomrule
\end{tabular}

\caption{Byte-level Tiny Shakespeare, bits per byte, mean and standard deviation over five seeds after 2{,}000 training steps. Lower is better. All models have about 0.41 million parameters and use the same training recipe; the learning rate is selected per model (Table~\ref{tab:sweep}). NeuraTensor is the released library with its default settings.}
\label{tab:lm}
\end{table}

\begin{figure}[t]
\centering
\includegraphics[width=0.78\linewidth]{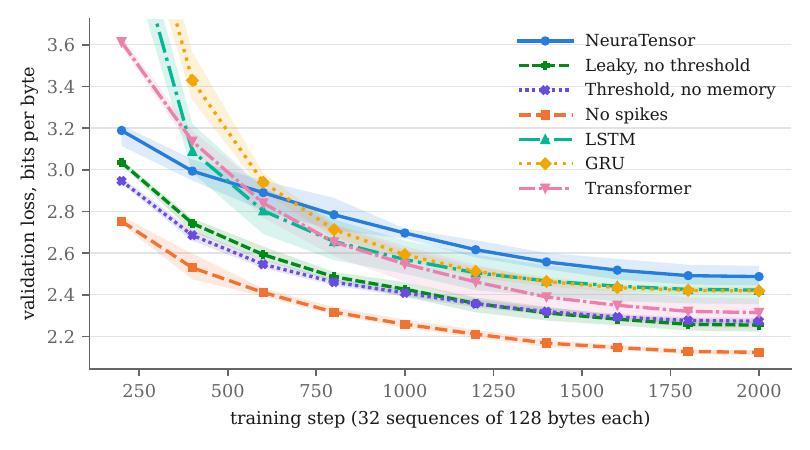}
\caption{Validation loss during the final runs. Lines are means over five seeds and bands span the lowest and highest seed.}
\label{fig:curves}
\end{figure}

Table~\ref{tab:lm} gives the test loss of the seven models and Figure~\ref{fig:curves} the validation loss during training. Appendix~\ref{app:seeds} lists every seed.

\paragraph{The released model against the baselines.} NeuraTensor with its default settings reaches \ntTest{} bits per byte and is the worst model in the table. It is \ntMinusTf{} above the Transformer, \ntMinusGru{} above the GRU and \ntMinusLstm{} above the LSTM, and each of these gaps is more than twice the larger of the two standard deviations involved.

\paragraph{The block without spikes.} Replacing the neurons with a SiLU, and changing nothing else, lowers the test loss from \ntTest{} to \siluTest{} bits per byte. That version is the best model in the table: it is \siluBelowTf{} below the Transformer, and its worst seed is better than the Transformer's best. The structure of the block, a selective state-space layer driven by a projected input and modulated by a gate, is therefore competitive at this scale, and the spiking layer in its released form costs \ntMinusSilu{} bits per byte, about eleven per cent of the loss.

\paragraph{Memory and binarisation separately.} The two intermediate variants each remove one of the two things a LIF neuron does. A leaky integrator without a threshold scores \leakyTest{}, and a threshold without a membrane scores \binTest{}; both are level with the Transformer. Measured from the block without spikes, adding the membrane alone costs \leakyCost{} bits per byte, adding the binary output alone costs \binCost{}, and adding both costs \ntMinusSilu{}. Neither property alone explains the result of the released model, and the two together cost slightly more than the sum of the parts. The next section shows that most of this cost is not a property of the neurons at all.

\paragraph{Learning rates.} Three of the four NeuraTensor variants and the LSTM select a learning rate of $10^{-2}$; the threshold variant, the GRU and the Transformer select $3\times10^{-3}$ (Table~\ref{tab:sweep}). In every case the selected value is interior to the grid.

\subsection{Where the cost of the spiking layer comes from}
\label{sec:surr}

The comparison above uses the neurons exactly as the library ships them. To find out where the \ntMinusSilu{} bits per byte go, we changed one thing at a time in the neuron layer and retrained. This section reports that search in full, including what did not help.

\paragraph{Protocol of the search.} Variants were first screened on seed~0 with two learning rates, $3\times10^{-3}$ and $10^{-2}$, keeping the better validation loss. \labVariants{} variants were screened this way; with the confirmation runs the search comes to \labRuns{} training runs, and Appendix~\ref{app:screen} lists every variant. The most promising were then put through the protocol of the main comparison: a learning-rate grid on seed~0 whose best value must be interior, followed by seeds 1 to 4. Selection used the validation split only. Because a variant picked for its seed-0 result will tend to look better on seed~0 than it is, we also quote the mean over the four seeds that played no part in the selection. The variants were written in a separate file built from the library's own normalisation and scan; with default options it reproduces the logits of the library exactly when given the same weights.

\begin{table}[t]
\centering\small
\begin{tabular}{llcccc}
\toprule
 & & \multicolumn{2}{c}{LIF neurons} & \multicolumn{2}{c}{Threshold, no memory} \\
Surrogate & Width & Validation & Test & Validation & Test \\
\midrule
Fast sigmoid & $k = 25$ & $2.567$ & $2.706$ & -- & -- \\
Fast sigmoid & $k = 10$$^\dagger$ & $2.498$ & $2.633$ & $2.274$ & $2.472$ \\
Fast sigmoid & $k = 5$ & $2.372$ & $2.556$ & $2.225$ & $2.433$ \\
Fast sigmoid & $k = 3$ & -- & -- & $2.181$ & $2.419$ \\
Fast sigmoid & $k = 2$ & $2.282$ & $2.485$ & $2.159$ & $2.348$ \\
Fast sigmoid & $k = 1$ & $2.255$ & $2.464$ & $2.158$ & $2.404$ \\
Fast sigmoid & $k = 0.5$ & $2.243$ & $2.448$ & $2.152$ & $2.353$ \\
Fast sigmoid & $k = 0.25$ & $2.240$ & $2.477$ & -- & -- \\
Fast sigmoid & $k = 0.1$ & $2.246$ & $2.477$ & -- & -- \\
\midrule
Rectangular & $w = 1$ & $2.235$ & $2.460$ & -- & -- \\
Rectangular & $w = 1.67$ & $2.239$ & $2.447$ & -- & -- \\
Rectangular & $w = 2.5$ & $2.235$ & $2.452$ & $2.197$ & $2.399$ \\
Rectangular & $w = 5$ & $2.257$ & $2.439$ & $2.193$ & $2.415$ \\
Rectangular & $w = 10$ & $2.271$ & $2.468$ & -- & -- \\
\bottomrule
\end{tabular}

\caption{Effect of the surrogate gradient, seed~0, bits per byte (best of two learning rates by validation). The forward pass is the same in every row of a column; only the derivative used for the step function in the backward pass changes. $^\dagger$~Library default. A dash means the combination was not run.}
\label{tab:surr}
\end{table}

\begin{figure}[t]
\centering
\includegraphics[width=0.88\linewidth]{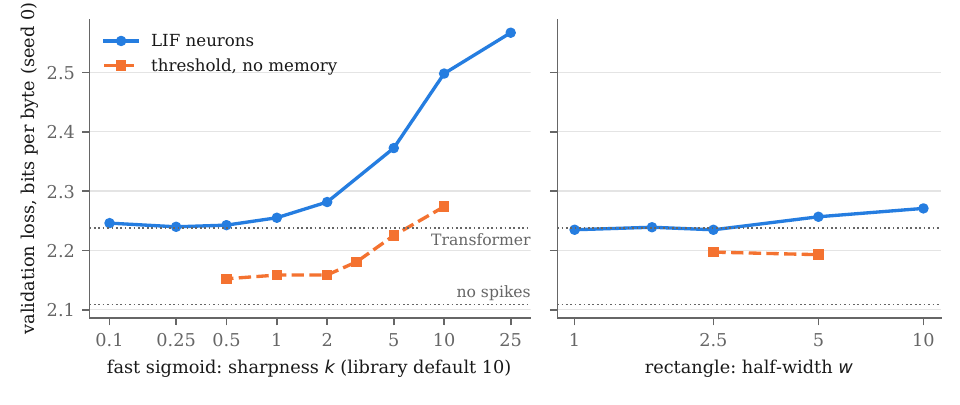}
\caption{Validation loss on seed~0 against the width of the surrogate. Left: fast sigmoid, where a smaller $k$ is a wider surrogate. Right: rectangular window of half-width $w$. Dotted lines mark the seed-0 validation loss of the block without spikes and of the Transformer.}
\label{fig:surr}
\end{figure}

\paragraph{The surrogate gradient is too narrow.} The library replaces the derivative of the spike with a fast sigmoid of sharpness $k=10$. Its peak value is 10, and at a distance of $0.5$ from the threshold it has already fallen to $1/36$ of that peak. Table~\ref{tab:surr} and Figure~\ref{fig:surr} vary the sharpness and nothing else. For the LIF neurons the validation loss falls steadily as the surrogate widens, from \surrFsSharp{} at $k=25$ to \surrFsDefault{} at the default and \surrFsWide{} at $k=0.5$, and it stays at that level down to $k=0.1$. A rectangular surrogate \citep{wu2018stbp}, equal to $1/(2w)$ within a distance $w$ of the threshold and zero outside, gives \surrRectBest{} at $w=2.5$ and changes by about 0.02 between $w=1$ and $w=5$. The threshold without a membrane shows the same dependence. That the scale of the surrogate matters much more than its shape agrees with what \citet{zenke2021robustness} found for spiking networks in general; a rectangular window around a threshold is also the straight-through estimator used to train binarised networks \citep{bengio2013ste,courbariaux2016bnn}. Nothing here is a new training method. The finding is specific to this library: its default is far from the good range, and the default is not a setting a user can change, because the model configuration of version 4.3.0 does not expose it.

\begin{table}[t]
\centering\small
\begin{tabular}{llccccc}
\toprule
 & & \multicolumn{2}{c}{Derivative} & \multicolumn{2}{c}{RMS gradient} & Share of \\
Weights & Surrogate & peak & mean & block 4 & block 1 & top 1\% \\
\midrule
Initial & Fast sigmoid, $k=10$ & 10 & 0.32 & $1.2\times10^{-5}$ & $2.8\times10^{-4}$ & 58\% \\
 & Fast sigmoid, $k=2$ & 2 & 0.28 & $5.4\times10^{-6}$ & $3.0\times10^{-5}$ & 39\% \\
 & Rectangular, $w=2.5$ & 0.2 & 0.15 & $2.0\times10^{-6}$ & $3.6\times10^{-6}$ & 20\% \\
\midrule
Trained & Fast sigmoid, $k=10$ & 10 & 0.10 & $4.4\times10^{-5}$ & $6.4\times10^{-5}$ & 92\% \\
 & Fast sigmoid, $k=2$ & 2 & 0.10 & $2.1\times10^{-5}$ & $1.1\times10^{-5}$ & 75\% \\
 & Rectangular, $w=2.5$ & 0.2 & 0.05 & $9.2\times10^{-6}$ & $2.8\times10^{-6}$ & 62\% \\
\bottomrule
\end{tabular}

\caption{The backward pass under three surrogates, for the same weights and the same batch of 32 validation sequences, so that the forward pass is identical within each group of rows. ``Initial'' is the model at initialisation and ``Trained'' the seed-0 model trained with the released settings. ``Mean'' averages the surrogate derivative over all neuron-steps and blocks. The gradient is that of the loss with respect to the input currents of the neurons. The last column is the share of the squared gradient carried by the 1\% of neuron-steps with the largest gradient, averaged over the four blocks.}
\label{tab:grad}
\end{table}

\paragraph{What the narrow surrogate does to the gradient.} Table~\ref{tab:grad} looks at the backward pass directly. The same weights and the same batch are used with three surrogates, so only the gradients differ. Two things stand out. First, the narrow surrogate concentrates the gradient: in the model trained with the released settings, where the typical potential sits \potMedianRel{} units from the threshold and only \potNearRel{}\% of neuron-steps are within $0.5$ of it, the top 1\% of neuron-steps carry \gradShareRelSharp{}\% of the squared gradient at the neuron inputs, against \gradShareRelRect{}\% with the rectangular window. Most neurons at most steps receive close to nothing, and the few that are near the threshold receive a derivative of up to 10. Second, that gain compounds through the stack: at initialisation the gradient at the first block is \gradGrowInitSharp{} times the gradient at the fourth with $k=10$ and \gradGrowInitRect{} times with the rectangle. Gradient clipping then rescales a signal that is dominated by a few entries. This is a description of one batch on two sets of weights, not a proof of mechanism, but it matches the screening results: with the default surrogate a model with two blocks does better than one with four or six (Appendix~\ref{app:screen}), and with a wide surrogate that dependence on depth goes away.

\paragraph{A slow membrane is the second cost.} With a wide surrogate in place, the initial decay of the membrane becomes the next factor. The library initialises every neuron at $\beta = 0.9$, a time constant of about ten steps. Starting at $0.5$ or at $0.7$ instead, or spreading the initial decays evenly between $0.05$ and $0.95$ across the neurons of each layer, lowers the seed-0 validation loss further (Appendix~\ref{app:screen}). The spread is the version we kept: it gives the layer a range of time constants to start from and leaves them free to move. Its exact range matters little. Spreads from 0.05 to 0.70, from 0.20 to 0.95 and from 0.05 to 0.99 end within 0.01 of the one we kept; a spread confined to slow neurons, from 0.50 to 0.95, is \spreadSlowWorse{} worse. What helps is that some neurons start fast.

\begin{table}[t]
\centering\small
\begin{tabular}{lccc}
\toprule
Model & Non-zero outputs & Validation & Test \\
\midrule
Released: LIF, fast sigmoid $k=10$ & 22\% & $2.487 \pm 0.034$ & $2.650 \pm 0.034$ \\
\midrule
LIF, rectangular & 28\% & $2.241 \pm 0.009$ & $2.449 \pm 0.023$ \\
\quad the same, in the modified library & 28\% & $2.242 \pm 0.007$ & $2.446 \pm 0.012$ \\
LIF, rectangular, spread decays & 27\% & $2.179 \pm 0.005$ & $2.407 \pm 0.010$ \\
\quad the same, in the modified library & 27\% & $2.182 \pm 0.008$ & $2.393 \pm 0.012$ \\
LIF, rectangular, $\beta_0 = 0.5$ & 26\% & $2.172 \pm 0.009$ & $2.395 \pm 0.027$ \\
LIF, rectangular, spread decays, signed spikes & 75\% & $2.145 \pm 0.013$ & $2.371 \pm 0.024$ \\
\midrule
Threshold, fast sigmoid $k=2$ & 21\% & $2.181 \pm 0.017$ & $2.400 \pm 0.033$ \\
Threshold, rectangular, signed spikes & 63\% & $2.187 \pm 0.025$ & $2.415 \pm 0.025$ \\
Threshold, fast sigmoid $k=2$, wider block & 14\% & $2.135 \pm 0.008$ & $2.372 \pm 0.017$ \\
\midrule
No spikes (real-valued) & 100\% & $2.123 \pm 0.010$ & $2.358 \pm 0.013$ \\
No spikes, wider block & 100\% & $2.101 \pm 0.011$ & $2.334 \pm 0.023$ \\
Transformer & -- & $2.314 \pm 0.070$ & $2.474 \pm 0.064$ \\
\bottomrule
\end{tabular}

\caption{Variants put through the full protocol: learning rate selected on seed~0, then five seeds, bits per byte, mean and standard deviation. The rectangular surrogate has $w=2.5$ throughout, ``threshold'' rows have no membrane, ``signed spikes'' take the values $-1$, $0$ and $+1$, and the ``wider block'' has $d=64$, $e=6$, $n=16$ and a rank-8 step-size projection. ``Non-zero outputs'' is the fraction of neuron-steps whose output is not zero on test text. The first row, the block without spikes and the Transformer are repeated from Table~\ref{tab:lm}. Rows marked ``in the modified library'' repeat the row above with the change implemented in the library's own source instead of the experimental file, with different random initialisations.}
\label{tab:best}
\end{table}

\paragraph{Confirmed results.} Table~\ref{tab:best} gives the variants that went through the full protocol.
\begin{itemize}
\item \emph{LIF neurons, rectangular surrogate.} Changing only the surrogate takes the model from \ntTest{} to \rectLabTest{} $\pm$ \rectLabStd{} bits per byte. The neurons, the reset, the binary spikes and every tensor computed at inference are those of the released model; only the backward pass differs.
\item \emph{LIF neurons, rectangular surrogate, spread decays.} Adding the spread of initial decays gives \spreadLabTest{} $\pm$ \spreadLabStd{}. Of the \gapDefault{} bits per byte that separated the released model from the block without spikes, \gapSpread{} remain.
\item \emph{LIF neurons, rectangular surrogate, all decays at 0.5.} Starting every neuron at $0.5$ instead of spreading them gives \betahalfLabTest{} $\pm$ \betahalfLabStd{}: the same mean, with more variation between seeds.
\item \emph{Threshold without a membrane, fast sigmoid with $k=2$.} A stateless binary unit reaches \thrfsLabTest{} $\pm$ \thrfsLabStd{} (\thrfsLabFresh{} on the four seeds not used for selection; seed~0 was a favourable draw). In this variant the state-space layer holds all the memory and the neurons only binarise its input.
\item \emph{Threshold without a membrane, in a wider block.} The best binary result combines the stateless unit with another allocation of the same parameter budget: width $d=64$, expansion 6, state size 16 and a rank-8 step-size projection in place of the full matrix (\thrwideParams{} parameters). It reaches \thrwideLabTest{} $\pm$ \thrwideLabStd{} (\thrwideLabFresh{} on the four fresh seeds) with \thrwideLabRate{}\% of its outputs non-zero, which makes it both the sparsest of the confirmed variants and the closest to the block without spikes of the standard shape, \thrwideGapStd{} away. The fair reference is the same shape without spikes, which reaches \siluwideLabTest{} $\pm$ \siluwideLabStd{}: in this shape the binary interface costs \thrwideGap{}.
\item \emph{Signed spikes.} A second threshold at $-\theta$ lets a neuron emit $+1$, $0$ or $-1$, with a symmetric reset. For the LIF layer with the rectangular surrogate and spread decays this gives \spreadsignedLabTest{} $\pm$ \spreadsignedLabStd{} (\spreadsignedLabFresh{} on the four fresh seeds). On test that is level with the block without spikes, \siluTest{} $\pm$ \siluTestStd{}; on validation it is still \signedValGap{} behind. The price is density: \spreadsignedLabRate{}\% of the neuron-steps emit a non-zero value, against \spreadLabRate{}\% for the binary layer, so the input of the state-space layer is still free of multiplications but no longer sparse. For the unit without a membrane, signed spikes do not help (\thrsignedLabTest{} $\pm$ \thrsignedLabStd{}). This variant changes the forward pass; it exists only in the experimental file and is not part of the patch.
\end{itemize}

\paragraph{Replication in the library.} The two LIF results were then repeated with the change written into a copy of the library's source (Section~\ref{sec:patch}) and the whole protocol run again, learning-rate grid included. The library initialises its weights in a different order from the experimental file, so all five seeds of these runs are independent of the search. They give \librectLabTest{} $\pm$ \librectLabStd{} for the rectangular surrogate alone and \libspreadLabTest{} $\pm$ \libspreadLabStd{} with the spread decays. These two rows are the numbers a user of the modified library should expect, and they are the ones quoted in the abstract.

\paragraph{How to read these numbers.} With both options of the patch the spiking model is \belowTfLibspread{} bits per byte below the Transformer on average, and its five seeds, \libspreadLabLo{} to \libspreadLabHi{}, all lie below the Transformer's mean of \tfTest{}. With five seeds and a Transformer whose own standard deviation is \tfTestStd{}, the difference is between two and three standard errors. On this corpus we read it as ``at least as good'', not as a clear win; Section~\ref{sec:enwik} repeats the comparison on a corpus that played no part in these choices. The differences to the GRU, to the LSTM and to the released model are many standard errors. The block without spikes is still the best model of the standard shape, \gapLibspread{} bits per byte below the patched library, which is also several standard errors: a binary interface is not free here, but with LIF neurons it costs about an eighth of what the released settings suggested. The rows of Table~\ref{tab:best} that come closer, the signed spikes and the stateless unit in a wider block, are results of the experimental file. They show that there is room left in the design of the neuron layer; they are not what the library does.

\begin{table}[t]
\centering\small
\begin{tabular}{lcccc}
\toprule
Blocks (expansion) & 2 (6) & 3 (4) & 4 (3) & 6 (2) \\
\midrule
LIF, fast sigmoid $k=10$ (default) & $2.319$ & $2.384$ & $2.413$ & $2.528$ \\
LIF, rectangular $w=2.5$ & $2.238$ & $2.210$ & $2.199$ & $2.195$ \\
No spikes & $2.146$ & $2.121$ & $2.099$ & $2.101$ \\
\bottomrule
\end{tabular}

\caption{Depth at a fixed budget of about 0.41 million parameters, validation loss on seed~0 in bits per byte. The step-size projection is low-rank (rank 8) in these runs so that the expansion factor can change with the number of blocks.}
\label{tab:depth}
\end{table}

\paragraph{Depth.} Table~\ref{tab:depth} supports the account of Table~\ref{tab:grad}. At a fixed parameter budget, the block without spikes improves slightly with depth and so does the LIF block with the rectangular surrogate. With the default surrogate the order is reversed: two blocks give \depthSharpB{}, four give \depthSharpD{} and six give \depthSharpF{}. Each additional spiking layer trained with the narrow surrogate makes the model worse.

\paragraph{Other changes.} Further changes were screened on seed~0 (Appendix~\ref{app:screen}). A learned threshold per neuron, removing the reset, and a gain of 2 or 4 on the input current made no difference or made things worse. Graded spikes, which send an integer count of up to 2, 3 or 7 per step and are trained with a straight-through rounding, improve on the default LIF layer (\scrLevB{}, \scrLevC{} and \scrLevG{} against \surrFsDefault{}) but less than widening the surrogate of the binary neuron does, and more levels do worse than fewer. Replacing half or a quarter of the neurons of each layer by units without a membrane helps the LIF layer with the rectangular surrogate (\scrFastHalf{} and \scrFastQuarter{} against \surrRectBest{}) but not once the decays are spread. Moving the parameters of the full-rank step-size projection to more width or depth through a low-rank projection, as Mamba does, changed the block without spikes by between $-0.02$ and $+0.03$ depending on the shape; for the spiking variants it improved the LIF layer with the rectangular surrogate by up to 0.04 and did nothing once the decays were spread.

\subsection{A second corpus}
\label{sec:enwik}

Every choice in Section~\ref{sec:surr} was made on one text. To check that the result does not depend on it, we repeated the comparison on a second corpus and changed nothing else. The corpus is a slice of \code{enwik8}~\cite{mahoney2006ltcb}, the first $10^8$ bytes of an English Wikipedia dump: the 1{,}115{,}394 bytes that start at byte 10{,}000{,}000, the length of Tiny Shakespeare, split by position in the same way. It is wiki markup, English prose mixed with XML tags, links and tables, and every model finds it harder.

No variant was screened on this corpus. Table~\ref{tab:enwik} has the released model, the two configurations of the modified library exactly as they came out of Section~\ref{sec:surr}, the block without spikes and the same three baselines. It also carries the two variants of Table~\ref{tab:best} that exist only in the experimental file, and the wider block without spikes that is the reference for one of them. The learning rate of each row was selected again on seed~0 over a grid whose best value is interior, and four more seeds were trained at that rate: \enwRuns{} runs in total. Every row selects the rate it selected on the first corpus (Appendix~\ref{app:enwik}).

\begin{table}[t]
\centering\small
\begin{tabular}{lccc}
\toprule
Model & Learning rate & Validation & Test \\
\midrule
NeuraTensor as released & $10^{-2}$ & $2.744 \pm 0.039$ & $2.807 \pm 0.021$ \\
\quad rectangular surrogate & $10^{-2}$ & $2.423 \pm 0.020$ & $2.557 \pm 0.011$ \\
\quad rectangular surrogate, spread decays & $10^{-2}$ & $2.337 \pm 0.007$ & $2.482 \pm 0.006$ \\
\quad the same with signed spikes$^\ddagger$ & $10^{-2}$ & $2.312 \pm 0.028$ & $2.461 \pm 0.014$ \\
\quad threshold unit, wider block$^\ddagger$ & $10^{-2}$ & $2.259 \pm 0.017$ & $2.432 \pm 0.015$ \\
\quad no spikes & $10^{-2}$ & $2.224 \pm 0.010$ & $2.420 \pm 0.017$ \\
\quad no spikes, wider block$^\ddagger$ & $10^{-2}$ & $2.213 \pm 0.014$ & $\mathbf{2.404 \pm 0.010}$ \\
\midrule
LSTM, 2 layers & $10^{-2}$ & $2.502 \pm 0.053$ & $2.607 \pm 0.034$ \\
GRU, 2 layers & $3\times10^{-3}$ & $2.596 \pm 0.041$ & $2.668 \pm 0.035$ \\
Transformer, 4 layers & $3\times10^{-3}$ & $2.509 \pm 0.034$ & $2.618 \pm 0.028$ \\
\bottomrule
\end{tabular}

\caption{The comparison repeated on a slice of \code{enwik8} of the same length as Tiny Shakespeare: bits per byte, mean and standard deviation over five seeds after 2{,}000 steps. Nothing was selected on this corpus except the learning rate of each row. The indented rows change only the neuron layer of the released model, or its shape where the row says so. ``Threshold unit'' is the binary unit without a membrane. $^\ddagger$~Implemented in the experimental file only; not part of the patch.}
\label{tab:enwik}
\end{table}

The order of the variants is the same as on Shakespeare and the distances are larger. The released model is again the worst row, at \enwRelTest{} bits per byte, \enwRelMinusTf{} above the Transformer. The rectangular surrogate alone brings it to \enwRectTest{}, below all three baselines, and with the spread of decays it reaches $\enwSpreadTest \pm \enwSpreadStd$. That is \enwTfMinusSpread{} below the Transformer; the five seeds of the spiking model lie between \enwSpreadLo{} and \enwSpreadHi{} and those of the Transformer between \enwTfLo{} and \enwTfHi{}, a difference of about \enwSpreadTfSE{} standard errors. On this corpus the comparison with the Transformer is not a tie. The block without spikes is still better than the patched library, by \enwGapSpread{}: the two options remove \enwClosed{}\% of the distance between the released model and the block without spikes, against \closedLibspread{}\% on Shakespeare.

The two variants of the experimental file keep their place as well. Signed spikes gain \enwSignedGain{} over the binary layer and stay \enwSignedGap{} above the block without spikes; on Shakespeare the two were level on test, so that agreement should not be read as more than it is. The stateless binary unit in the wider block reaches $\enwThrWideTest \pm \enwThrWideStd$ with \enwThrWideRate{}\% of its outputs non-zero. That is \enwThrWideGap{} above the wider block without spikes and \enwThrWideGapStd{} above the block without spikes of the standard shape, the smallest distance between a binary and a real-valued model in this report.

\paragraph{A Transformer with dropout.} The Transformer baseline has no dropout, and a reader may ask whether that holds it back. We trained it with dropout 0.1 and 0.2 in its layers on seed~0 of both corpora, with three learning rates each. Its validation loss got worse in every case: \shkTfDropAVal{} and \shkTfDropBVal{} against \shkTfValSeedZero{} on Shakespeare, \enwTfDropAVal{} and \enwTfDropBVal{} against \enwTfValSeedZero{} on the Wikipedia slice. After 2{,}000 steps these models are limited by how fast they fit, not by overfitting, which is also why the comparison says nothing about longer training.

\subsection{Streaming equivalence}
\label{sec:stream}

The claim of Section~\ref{sec:impl} is that a sequence fed in pieces gives the same result as one full pass. We test it directly: a 256-byte sequence is run once as a whole, then again one byte at a time and in pieces of 16 bytes with the state carried between calls, and the two sets of logits are compared. The spikes of every neuron at every step are recorded in both runs and compared too, because a single spike that flips would be a real difference and not rounding.

\begin{table}[t]
\centering\small
\begin{tabular}{llrccc}
\toprule
Model & Device & Piece & Max. logit diff. & Same top byte & Spikes that differ \\
\midrule
pico, trained & CPU & 1 & $1.7\times10^{-5}$ & 100.0\% & 0 of 196,608 \\
pico, trained & CPU & 16 & $1.1\times10^{-5}$ & 100.0\% & 0 of 196,608 \\
pico, trained & Apple GPU & 1 & $1.5\times10^{-5}$ & 100.0\% & 0 of 196,608 \\
pico, trained & Apple GPU & 16 & $9.5\times10^{-6}$ & 100.0\% & 0 of 196,608 \\
pico, random weights & CPU & 1 & $8.3\times10^{-7}$ & 100.0\% & 0 of 196,608 \\
pico, random weights & CPU & 16 & $8.3\times10^{-7}$ & 100.0\% & 0 of 196,608 \\
pico, random weights & Apple GPU & 1 & $9.5\times10^{-7}$ & 100.0\% & 0 of 196,608 \\
pico, random weights & Apple GPU & 16 & $3.6\times10^{-7}$ & 100.0\% & 0 of 196,608 \\
nano, random weights & CPU & 1 & $1.1\times10^{-6}$ & 100.0\% & 0 of 884,736 \\
nano, random weights & CPU & 16 & $8.3\times10^{-7}$ & 100.0\% & 0 of 884,736 \\
nano, random weights & Apple GPU & 1 & $1.1\times10^{-6}$ & 100.0\% & 0 of 884,736 \\
nano, random weights & Apple GPU & 16 & $1.1\times10^{-6}$ & 100.0\% & 0 of 884,736 \\
\bottomrule
\end{tabular}

\caption{Full pass against streaming on a 256-byte sequence. The trained model is seed~0 of the comparison; its logits reach magnitude \streamLogitScale{}. ``Spikes that differ'' counts neuron-steps whose binary output is not identical in the two runs.}
\label{tab:stream}
\end{table}

Table~\ref{tab:stream} gives the result for the trained \code{pico} model, for the same model with random weights, and for the \code{nano} preset with random weights, which includes a windowed attention layer and its key-value cache. ``Piece'' is the number of bytes fed per call. In every case the two runs produce exactly the same spikes, the same most likely next byte at every position, and logits that differ by at most $\streamWorst$. The difference is the rounding expected from grouping the scan by chunk. The test covers one sequence length, two piece sizes and two devices; it does not cover \code{bfloat16}, where Section~\ref{sec:mixed} shows larger differences of a different origin.

\subsection{Long streams}
\label{sec:long}

\begin{figure}[t]
\centering
\includegraphics[width=0.9\linewidth]{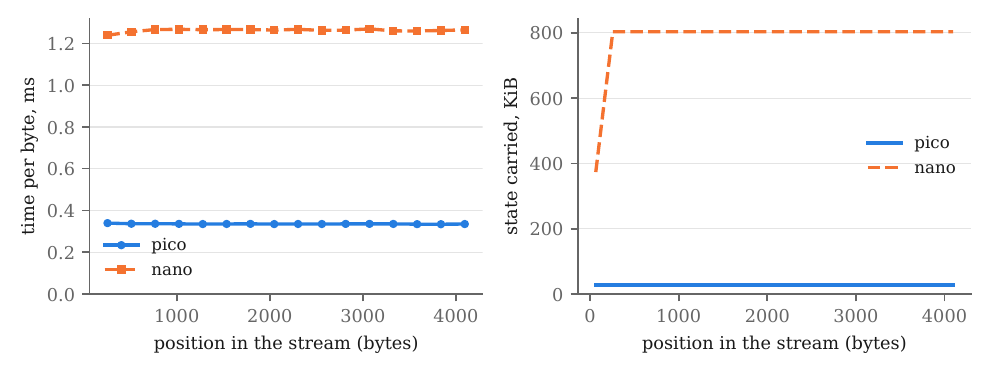}
\caption{One stream of \streamLen{} bytes fed one byte at a time on the CPU. Left: median time per byte in successive windows of the stream. Right: size of the state carried between calls. \code{pico} is the trained model; \code{nano} has random weights and one attention layer with a window of 256 tokens.}
\label{fig:stream}
\end{figure}

A fixed-size state should give a cost per token that does not depend on how much has been read. Figure~\ref{fig:stream} checks this on a stream of \streamLen{} bytes, 32 times the training length. For \code{pico} the time per byte is \picoLatFirst{}~ms at the start and \picoLatLast{}~ms at the end, and the state stays at \stateFloats{} floats throughout. For \code{nano} the state grows while the attention window fills, reaches \nanoStateLastKb{}~KiB after 256 bytes and stays there; the time per byte goes from \nanoLatFirst{} to \nanoLatLast{}~ms.

Constant cost says nothing about whether the model \emph{uses} a longer context. The comparison in Table~\ref{tab:lm} resets the state every 128 bytes. If instead the state is carried across the whole test split as one stream of \testBytes{} bytes, the trained model scores \bpbStream{} bits per byte against \bpbWindowed{} with resets: slightly worse, not better. The model was trained only on windows of 128 bytes that start from an empty state, and it does not generalise for free to states older than that. Training on longer or carried-over sequences is the obvious remedy and was not tried here.

\subsection{Speed}
\label{sec:speed}

\begin{table}[t]
\centering\small
\begin{tabular}{lccc}
\toprule
 & Training step & Full pass & One byte, streaming \\
Model & ms & ms per byte & ms \\
\midrule
NeuraTensor & 484 & 0.0903 & 0.330 \\
Leaky, no threshold & 480 & 0.0806 & n/a \\
Threshold, no memory & 392 & 0.0741 & n/a \\
No spikes & 383 & 0.0738 & n/a \\
LSTM & 46 & 0.0147 & 0.043 \\
GRU & 42 & 0.0146 & 0.041 \\
Transformer & 35 & 0.0107 & n/a \\
\bottomrule
\end{tabular}

\caption{Time on the laptop CPU, medians. Training step: forward, backward and update on a batch of 32 sequences of 128 bytes. Full pass: one sequence of 256 bytes (128 for the Transformer, its maximum) without gradients. One byte, streaming: one call with one byte and the carried state; ``n/a'' marks models for which this was not measured.}
\label{tab:speed}
\end{table}

Table~\ref{tab:speed} lists three timings on the CPU for all seven models. NeuraTensor is the slowest in each column. A training step takes \ntStepCpu{}~ms against \lstmStepCpu{}~ms for the LSTM and \tfStepCpu{}~ms for the Transformer, a factor of ten or more, and one streamed byte takes \ntOneByte{}~ms against \lstmOneByte{}~ms for the LSTM. The baselines run inside optimised library kernels; NeuraTensor runs as many small PyTorch operations, and at this model size the per-operation overhead dominates.

The four block variants locate the cost. Removing the neuron loop altogether, in the two variants without a membrane, shortens the training step from \ntStepCpu{} to \siluStepCpu{}~ms. The neuron loop therefore accounts for roughly a fifth of the step, and the rest is mostly the scan and its recomputation under activation checkpointing. Section~\ref{sec:scan} looks at the scan in isolation.

Two remarks put the numbers in context. First, they are for a model of 0.4 million parameters, where fixed overheads weigh most; the relative cost of the linear layers grows with width and these ratios should not be extrapolated to the larger presets, whose training we did not time. Second, the same loop structure that is slow in eager PyTorch is what \code{torch.compile} removes at inference: the figure in Section~\ref{sec:impl} is \compRatio{}$\times$ on this CPU. We did not measure compiled training.

\subsection{When the parallel scan pays off}
\label{sec:scan}

\begin{table}[t]
\centering\small
\begin{tabular}{lrcccc}
\toprule
Device & Steps & Prefix scan, ms & Plain loop, ms & Loop / scan & Largest difference \\
\midrule
CPU & 64 & 1.13 & 0.94 & 0.8 & $4.8\times10^{-7}$ \\
CPU & 256 & 4.40 & 3.79 & 0.9 & $4.8\times10^{-7}$ \\
CPU & 1,024 & 17.33 & 15.20 & 0.9 & $4.8\times10^{-7}$ \\
CPU & 4,096 & 69.33 & 60.23 & 0.9 & $7.2\times10^{-7}$ \\
\midrule
Apple GPU & 64 & 1.03 & 2.83 & 2.7 & $3.6\times10^{-7}$ \\
Apple GPU & 256 & 1.80 & 8.85 & 4.9 & $7.2\times10^{-7}$ \\
Apple GPU & 1,024 & 5.17 & 33.91 & 6.6 & $6.0\times10^{-7}$ \\
Apple GPU & 4,096 & 16.70 & 136.23 & 8.2 & $7.2\times10^{-7}$ \\
\bottomrule
\end{tabular}

\caption{The chunked prefix scan of the library against its plain sequential loop on the state-space recurrence alone (192 channels and $n=8$ as in \code{pico}, batch 1, no gradients). ``Loop / scan'' above one means the scan is faster. The last column is the largest absolute difference between the two outputs.}
\label{tab:scan}
\end{table}

\begin{table}[t]
\centering\small
\begin{tabular}{lcccccccc}
\toprule
Chunk & 1 & 4 & 8 & 16 & 32 & 64 & 128 & 256 \\
\midrule
Time, ms & 21.9 & 20.3 & 13.5 & 9.9 & 17.3 & 12.4 & 8.7 & 6.7 \\
\bottomrule
\end{tabular}

\caption{Time of the scan on 1{,}024 steps on the CPU as a function of the chunk size. The library default is 32.}
\label{tab:chunk}
\end{table}

A parallel scan does more arithmetic than a loop, about $\log_2 c$ times as much for chunks of $c$ steps, and pays off only if the hardware runs that arithmetic in parallel. Table~\ref{tab:scan} compares the two on the recurrence alone. On the CPU the scan is not faster than the loop at any length we tried; the ratio stays near \scanLongRatioCpu{}. On the Apple GPU, where each operation of the loop pays a fixed dispatch cost, the scan is faster at every length and \scanLongRatioGpu{} times faster at 4{,}096 steps. The two always agree to better than $10^{-6}$.

With gradients the picture changes. For a forward and backward pass on the training shape (batch 32, 128 steps), the scan takes \scanTrainCpu{}~ms against \loopTrainCpu{}~ms for the loop on the CPU, but \scanTrainGpu{}~ms against \loopTrainGpu{}~ms on the Apple GPU: activation checkpointing recomputes every chunk in the backward pass, and on that device the recomputation costs more than the scan saves. Checkpointing is a memory optimisation, and at 128 steps there is little memory to save.

The chunk size matters as well (Table~\ref{tab:chunk}). On 1{,}024 steps the default of 32 is not the fastest setting on this CPU; a chunk of 256 is more than twice as fast, and the dependence is not monotonic. We did not tune the chunk for the experiments, and a user who cares about speed should measure it on the target device.

\subsection{Mixed precision}
\label{sec:mixed}

\begin{table}[t]
\centering\small
\begin{tabular}{lcccc}
\toprule
Device & float32, bits/byte & bfloat16, bits/byte & Max. logit diff. & Same top byte \\
\midrule
CPU & 2.3934 & 2.3919 & 4.72 & 96.4\% \\
Apple GPU & 2.3934 & 2.3919 & 4.72 & 96.4\% \\
\bottomrule
\end{tabular}

\caption{The trained \code{pico} model on 8{,}192 bytes of held-out text in 32-bit floats and with the linear layers in \code{bfloat16}; the neurons and the scan stay in 32 bits in both cases.}
\label{tab:mixed}
\end{table}

Keeping the neurons and the scan in 32 bits does not make a mixed-precision model equal to the 32-bit one. Table~\ref{tab:mixed} compares the two on the same text. The average loss is the same to the third decimal, but individual logits move by up to several units and the most likely byte changes at 3.6\% of the positions. The cause is the threshold: the input current of a neuron is computed by a linear layer in \code{bfloat16}, and when the potential is close to the threshold a rounding error in the current is enough to add or remove a spike, which then changes everything downstream. The 32-bit islands protect the recurrences from accumulating error; they cannot protect a discontinuous function from small errors in its input. For the same reason, a model should be evaluated at the precision it will be served in.

\subsection{Spike statistics}

\begin{figure}[t]
\centering
\includegraphics[width=0.92\linewidth]{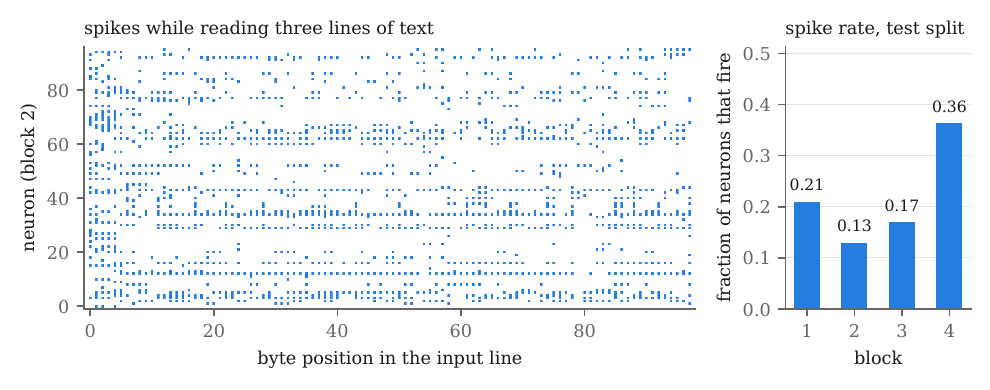}
\caption{Left: spikes of 96 neurons of the second block of the trained model while it reads three lines of text. Right: fraction of neuron-steps with a spike in each block, on the test split.}
\label{fig:spikes}
\end{figure}

\begin{table}[t]
\centering\small
\begin{tabular}{lrr}
\toprule
 & Real-valued input & Binary input, measured rates \\
\midrule
$W_\Delta$, $W_B$, $W_C$: multiply-accumulate & 39,936 & 0 \\
$W_\Delta$, $W_B$, $W_C$: accumulate only & 0 & 8,697 \\
$W_{\mathrm{in}}$, $W_{\mathrm{out}}$: multiply-accumulate & 55,296 & 55,296 \\
\bottomrule
\end{tabular}

\caption{Arithmetic operations of one block for one step of \code{pico}, counted from the equations of Section~\ref{sec:arch} with the measured spike rates. The scan itself and the gate are the same in both columns and are left out.}
\label{tab:ops}
\end{table}

The trained model fires in \spikeLayers{} of the neuron-steps in blocks one to four, \spikeMean{} on average (Figure~\ref{fig:spikes}). The rates were not regularised; the training loss has no term for them. Across the five seeds the average rate is \spikeSeedsMean{}. Of the 768 neurons, \silentTotal{} never fire on the test split and none fires at every step. The learned decays stay close to their initial value of 0.9: their means per block are \betaLayers{}.

The seed-0 model trained with the two options of Section~\ref{sec:patch} fires somewhat more and more evenly: \spreadSpikeLayers{} in the four blocks, \spreadSpikeMean{} on average, and none of its neurons is silent. Its decays were initialised evenly between 0.05 and 0.95 and are still spread after training, with quartiles \spreadBetaQ{} and a range from \spreadBetaMin{} to \spreadBetaMax{}.

The one quantitative benefit of the binary interface that can be stated without hardware is a count of operations (Table~\ref{tab:ops}). The three projections that read the spikes, $W_\Delta$, $W_B$ and $W_C$, need \opsProj{} multiply-accumulate operations per step if their input is real-valued. With a binary input they need no multiplications: each neuron that fires adds one column, and with the measured rates that is \opsAcc{} additions on average (\opsAccRange{} depending on the block). For the model trained with the two new options the same count is \spreadOpsAcc{}. The input and output projections of the block, \opsOther{} multiply-accumulates, are unaffected, so the projections that benefit are \opsShare{}\% of the block's dense arithmetic. This is a count and not a measurement. On a CPU or a GPU a sparse binary input is not faster than a dense one unless the code exploits it, the library does not, and we make no claim about energy.

\section{Limitations}

\paragraph{Scale.} The comparison uses small corpora of about one megabyte, models of about 0.4 million parameters, 2{,}000 training steps and five seeds. Rankings at this scale do not predict rankings at the scale where language models are useful, and the larger presets of Table~\ref{tab:presets} are not evaluated here. Nothing in this report supports a claim about them.

\paragraph{Tuning.} Only the learning rate was tuned, on one seed and a grid with a factor of three between values. A first pass of this study selected the rate on 600-step runs; that favoured rates too large for the 2{,}000-step runs, most visibly for the LSTM, and was discarded in favour of selection at the full length. The baselines use standard configurations without regularisation; dropout was tried for the Transformer and made it worse at this budget (Section~\ref{sec:enwik}). A more careful search could move every row of Table~\ref{tab:lm}, in either direction.

\paragraph{A search has its own bias.} Section~\ref{sec:surr} tried \labVariants{} variants of one model and none of the baselines. Picking the best of many variants by their seed-0 validation loss favours the variants, even with the test split untouched. We limit this by confirming on seeds that played no part in the selection and by repeating the confirmed variants in a second implementation, and we report the fresh-seed means next to the five-seed means. The second corpus of Section~\ref{sec:enwik}, on which no variant was selected, removes the selection effect of the data; it does not remove the asymmetry of effort. The baselines did not receive a comparable search: a Transformer with a tuned warm-up or a different width-to-depth ratio might do better than the one here. The claim that survives this asymmetry is the internal one, between versions of the same block that differ in one training setting; the claim relative to the baselines is weaker.

\paragraph{Why the wide surrogate works is only partly shown.} The experiments establish that the width of the surrogate matters and by how much. Table~\ref{tab:grad} shows that the narrow surrogate concentrates the gradient on a small fraction of neuron-steps and amplifies it from block to block, on one batch and two sets of weights. We did not follow these quantities during training, nor test whether a narrow surrogate with a rescaled peak, or with a different clipping threshold, would close the gap by itself.

\paragraph{Context length.} Evaluation resets the state every 128 bytes. That is the fair condition for a Transformer with learned positions, but it does not exercise the property that motivates recurrent models, a state that outlives the training window. Section~\ref{sec:long} reports one number on that, for NeuraTensor only.

\paragraph{Training cost.} On the CPU a training step of NeuraTensor takes about ten times as long as a step of an LSTM or a Transformer of the same size (Table~\ref{tab:speed}). Most of that time is the state-space scan with its checkpointing, not the neuron loop, and the parallel scan brings no gain over a plain loop on this CPU (Section~\ref{sec:scan}).

\paragraph{No energy or hardware results.} Spike rates are reported because they describe the trained model. A lower spike rate does not make the PyTorch implementation faster, since dense tensors are computed either way, and this report contains no measurement on event-driven or neuromorphic hardware.

\paragraph{Maturity.} The library is in beta, its interfaces may change, and no trained weights are published.

\paragraph{Design choices not tested.} Mamba places a short causal convolution before its state-space layer and NeuraTensor does not; that was not tried. The low-rank step-size projection was only screened on one seed, apart from the wider block of Table~\ref{tab:best}. The signed spikes and the unit without a membrane exist only in the experimental file; their streaming behaviour, speed and behaviour in mixed precision were not measured. The neuron layer was studied with the rest of the block fixed, and the interaction of the surrogate with the attention layers of the larger presets is unknown.

\section{Availability}

NeuraTensor is released under the Apache~2.0 licence and is installed from PyPI under the name \code{neuratensor}; the experiments here use version~4.3.0 \citep{neuratensor2026}. No trained weights are distributed. The two training options of Section~\ref{sec:patch} are not part of that release. They are distributed with the source of this report as a patch against 4.3.0, together with the test that compares the patched library with the release, the scripts that produced every number, table and figure here, and the result file of every training run.

One point that users should know: when the inference engine is used, the package sends anonymous usage telemetry by default (library and Python version, operating system, model preset, device type, batch shape, latency and spike rate; never inputs or outputs). It is turned off by setting the environment variable \code{NEURATENSOR\_TELEMETRY} to \code{0}, or \code{DO\_NOT\_TRACK} to \code{1}, and it was off for every run in this report.

\section*{Acknowledgments and disclosure}

The experiment scripts, the figures and the text of this report were prepared with the assistance of an AI coding assistant (Claude, Anthropic). The author reviewed the code, the measurements and the text, and is responsible for all of them.

\bibliographystyle{plainnat}
\bibliography{refs}

\appendix

\section{The chunked scan, step by step}
\label{app:scan}

For one chunk of $c$ steps the inputs are the decays $a_1,\dots,a_c$ and the increments $b_1,\dots,b_c$ of the recurrence $h_t = a_t h_{t-1} + b_t$, and the state $h_0$ that enters the chunk. All quantities are tensors of shape [batch, $d_i$, $n$] per step and the operations are element-wise.

\begin{enumerate}
\item Fold the entering state into the first step: $b_1 \leftarrow b_1 + a_1 h_0$.
\item Set the offset $o \leftarrow 1$. While $o < c$:
  \begin{enumerate}
  \item for every $t > o$ at once: $b_t \leftarrow b_t + a_t\, b_{t-o}$;
  \item if $2o < c$, for every $t > o$ at once: $a_t \leftarrow a_t\, a_{t-o}$;
  \item $o \leftarrow 2o$.
  \end{enumerate}
\item Now $b_t = h_t$ for every $t$ in the chunk. Return $\sum_j C_{t,j}\, b_{t,\cdot,j}$ for every $t$ and the state $h_c = b_c$ for the next chunk. The skip term $D \odot s_t$ of the output is added once, after all chunks.
\end{enumerate}

At the start of a round with offset $o$, the pair $(a_t, b_t)$ represents the composition of the last $\min(o, t)$ affine maps that end at step $t$; combining it with the pair at $t-o$ doubles that span. After $\lceil \log_2 c \rceil$ rounds every position holds the composition of all maps from the start of the chunk, applied to $h_0$. The updates in (a) and (b) read values from before the round, which is what the implementation does when it runs out of place under automatic differentiation; under \code{torch.no\_grad()} it runs in place, where the element-wise right-hand sides are evaluated in full before the assignment.

A chunk costs $O(c \log c)$ element-wise operations in $\lceil \log_2 c \rceil$ tensor instructions, against $O(c)$ operations in $c$ tensor instructions for the plain loop. The scan therefore does more arithmetic in fewer, larger instructions. Whether that is faster depends on the cost of dispatching an instruction on the device, which Section~\ref{sec:scan} measures.

\section{Hyperparameters}
\label{app:hyper}

\begin{table}[H]
\centering\small
\begin{tabular}{ll}
\toprule
\multicolumn{2}{l}{\emph{Shared by all models}} \\
\midrule
Data & bytes of Tiny Shakespeare or of the \code{enwik8} slice; 90/5/5\% split \\
Vocabulary & 256 \\
Sequence length, batch size & 128, 32 \\
Optimiser & AdamW, $\beta_1 = 0.9$, $\beta_2 = 0.95$, weight decay 0.01 \\
Schedule & 100 steps linear warm-up, cosine decay to zero \\
Gradient clipping & global norm 1.0 \\
Steps & 2{,}000, for learning-rate selection and for final runs \\
Seeds & 0 for selection; 0 to 4 for final runs \\
Embedding & $\mathcal{N}(0, 0.02^2)$, tied to the output layer \\
Precision & 32-bit floats \\
\midrule
\multicolumn{2}{l}{\emph{NeuraTensor (\code{pico}), 414{,}436 parameters}} \\
\midrule
Width $d$, blocks, expansion & 96, 4, 2 ($d_i = 192$) \\
State size $n$ & 8 \\
Neurons & $\beta$ initialised to 0.9 and learned, $\theta = 1$, fast sigmoid with $k = 10$ \\
Scan chunk & 32 \\
Attention & none \\
\midrule
\multicolumn{2}{l}{\emph{Block variants}} \\
\midrule
Leaky, no threshold & 414{,}436 parameters; $\beta$ initialised to 0.9 and learned \\
Threshold, no memory & 413{,}668 parameters; $\theta = 1$, fast sigmoid with $k = 10$ \\
No spikes & 413{,}668 parameters \\
\midrule
\multicolumn{2}{l}{\emph{Confirmed variants of Section~\ref{sec:surr}}} \\
\midrule
Rectangular surrogate & as NeuraTensor, derivative $1/(2w)$ for $|v - \theta| < w$, $w = 2.5$ \\
Spread decays & in addition, $\beta$ initialised evenly from 0.05 to 0.95 in each layer \\
All decays at 0.5 & rectangular surrogate, $\beta$ initialised to 0.5 \\
Signed spikes & spread decays; $s = \mathbf{1}[v \ge \theta] - \mathbf{1}[v \le -\theta]$ \\
Threshold, fast sigmoid & as ``threshold, no memory'', with $k = 2$ \\
Wider block & $d = 64$, expansion 6, 4 blocks, $n = 16$, $W_\Delta$ of rank 8 \\
\midrule
\multicolumn{2}{l}{\emph{LSTM, 411{,}008 parameters; GRU, 414{,}400 parameters}} \\
\midrule
Layers, hidden size & 2, 152 (LSTM); 2, 175 (GRU) \\
Embedding width & equal to the hidden size \\
\midrule
\multicolumn{2}{l}{\emph{Transformer, 410{,}256 parameters}} \\
\midrule
Layers, width, heads & 4, 88, 4 \\
Feed-forward & width 352, GELU \\
Normalisation & pre-norm LayerNorm, plus one after the last layer \\
Positions & learned, 128 \\
Dropout & none \\
\bottomrule
\end{tabular}
\caption{Configuration of the comparison in Section~\ref{sec:exp}.}
\label{tab:hyper}
\end{table}

\section{Results per seed}
\label{app:seeds}

\begin{table}[H]
\centering\small
\begin{tabular}{lccccc}
\toprule
Model & Seed 0 & Seed 1 & Seed 2 & Seed 3 & Seed 4 \\
\midrule
NeuraTensor & $2.645$ & $2.598$ & $2.688$ & $2.647$ & $2.670$ \\
Leaky, no threshold & $2.440$ & $2.494$ & $2.520$ & $2.477$ & $2.465$ \\
Threshold, no memory & $2.466$ & $2.487$ & $2.503$ & $2.522$ & $2.502$ \\
No spikes & $2.374$ & $2.367$ & $2.361$ & $2.346$ & $2.343$ \\
LSTM & $2.497$ & $2.595$ & $2.548$ & $2.598$ & $2.520$ \\
GRU & $2.526$ & $2.551$ & $2.514$ & $2.559$ & $2.556$ \\
Transformer & $2.423$ & $2.397$ & $2.512$ & $2.487$ & $2.551$ \\
\bottomrule
\end{tabular}

\caption{Test loss in bits per byte of each final run.}
\label{tab:seeds}
\end{table}

\section{The second corpus}
\label{app:enwik}

Tables~\ref{tab:enwiksweep} and~\ref{tab:enwikseeds} give the learning-rate selection and the individual seeds of the comparison of Section~\ref{sec:enwik}. Everything except the data is as in Table~\ref{tab:hyper}.

\begin{table}[H]
\centering\small
\begin{tabular}{lcccccc}
\toprule
Model & $3\times10^{-4}$ & $10^{-3}$ & $3\times10^{-3}$ & $10^{-2}$ & $3\times10^{-2}$ & $10^{-1}$ \\
\midrule
NeuraTensor as released & -- & $3.098$ & $2.767$ & $\mathbf{2.723}$ & $2.975$ & -- \\
\quad rectangular surrogate & -- & $2.836$ & $2.559$ & $\mathbf{2.456}$ & $2.519$ & -- \\
\quad rectangular surrogate, spread decays & -- & $2.663$ & $2.418$ & $\mathbf{2.345}$ & $2.372$ & -- \\
\quad the same with signed spikes$^\ddagger$ & -- & $2.576$ & $2.339$ & $\mathbf{2.284}$ & $2.367$ & -- \\
\quad threshold unit, wider block$^\ddagger$ & -- & -- & $2.332$ & $\mathbf{2.249}$ & $2.358$ & -- \\
\quad no spikes & -- & $2.410$ & $2.261$ & $\mathbf{2.239}$ & $2.304$ & -- \\
\quad no spikes, wider block$^\ddagger$ & -- & -- & $2.240$ & $\mathbf{2.193}$ & $2.258$ & -- \\
\midrule
LSTM, 2 layers & -- & -- & $2.862$ & $\mathbf{2.566}$ & $2.640$ & $3.032$ \\
GRU, 2 layers & -- & $3.102$ & $\mathbf{2.530}$ & $2.972$ & $2.956$ & -- \\
Transformer, 4 layers & $3.399$ & $2.738$ & $\mathbf{2.508}$ & $2.622$ & -- & -- \\
\bottomrule
\end{tabular}

\caption{Second corpus: validation loss in bits per byte of seed~0 after 2{,}000 steps. The value in bold is the rate used for all five seeds.}
\label{tab:enwiksweep}
\end{table}

\begin{table}[H]
\centering\small
\begin{tabular}{lccccc}
\toprule
Model & Seed 0 & Seed 1 & Seed 2 & Seed 3 & Seed 4 \\
\midrule
NeuraTensor as released & 2.795 & 2.780 & 2.831 & 2.806 & 2.824 \\
\quad rectangular surrogate & 2.557 & 2.571 & 2.541 & 2.561 & 2.553 \\
\quad rectangular surrogate, spread decays & 2.476 & 2.480 & 2.477 & 2.490 & 2.487 \\
\quad the same with signed spikes$^\ddagger$ & 2.456 & 2.456 & 2.449 & 2.459 & 2.484 \\
\quad threshold unit, wider block$^\ddagger$ & 2.426 & 2.417 & 2.422 & 2.453 & 2.443 \\
\quad no spikes & 2.403 & 2.412 & 2.415 & 2.425 & 2.447 \\
\quad no spikes, wider block$^\ddagger$ & 2.389 & 2.416 & 2.411 & 2.402 & 2.405 \\
\midrule
LSTM, 2 layers & 2.635 & 2.602 & 2.635 & 2.552 & 2.609 \\
GRU, 2 layers & 2.614 & 2.706 & 2.688 & 2.661 & 2.671 \\
Transformer, 4 layers & 2.631 & 2.608 & 2.582 & 2.615 & 2.656 \\
\bottomrule
\end{tabular}

\caption{Second corpus: test loss in bits per byte of each final run.}
\label{tab:enwikseeds}
\end{table}

\section{The search over variants of the neuron layer}
\label{app:screen}

\begin{table}[H]
\centering\small
\begin{tabular}{lcccc}
\toprule
Variant & $10^{-3}$ & $3\times10^{-3}$ & $10^{-2}$ & $3\times10^{-2}$ \\
\midrule
LIF, rectangular & $2.563$ & $2.328$ & $\mathbf{2.235}$ & $2.322$ \\
\quad the same, in the modified library & $2.566$ & $2.347$ & $\mathbf{2.239}$ & $2.286$ \\
LIF, rectangular, spread decays & $2.422$ & $2.242$ & $\mathbf{2.170}$ & $2.214$ \\
\quad the same, in the modified library & $2.444$ & $2.237$ & $\mathbf{2.177}$ & $2.233$ \\
LIF, rectangular, $\beta_0 = 0.5$ & $2.404$ & $2.218$ & $\mathbf{2.165}$ & $2.198$ \\
LIF, rectangular, spread decays, signed spikes & $2.375$ & $2.178$ & $\mathbf{2.124}$ & $2.169$ \\
Threshold, fast sigmoid $k=2$ & $2.331$ & $2.184$ & $\mathbf{2.159}$ & $2.245$ \\
Threshold, rectangular, signed spikes & $2.390$ & $2.209$ & $\mathbf{2.163}$ & $2.203$ \\
Threshold, fast sigmoid $k=2$, wider block & -- & $2.179$ & $\mathbf{2.129}$ & $2.228$ \\
No spikes, wider block & -- & $2.119$ & $\mathbf{2.101}$ & $2.147$ \\
\bottomrule
\end{tabular}

\caption{Learning-rate selection for the confirmed variants of Table~\ref{tab:best}: validation loss in bits per byte of seed~0 after 2{,}000 steps. The value in bold was used for all five seeds.}
\label{tab:sweeplab}
\end{table}

Table~\ref{tab:sweeplab} gives the learning-rate grids of the confirmed variants and Table~\ref{tab:screen} lists every variant that was screened, sorted by validation loss. Each row is one configuration trained on seed~0 with learning rates $3\times10^{-3}$ and $10^{-2}$ (a few rows have further rates from the confirmation runs); the row reports the run with the better validation loss. Differences of a few hundredths between rows are within the variation across seeds seen in Table~\ref{tab:best} and should not be read as rankings. The columns are: the neuron (LIF with membrane and reset; threshold without membrane; leaky integrator without threshold; or none); the values the layer can emit; the surrogate (``f.s.'' is the fast sigmoid with sharpness $k$, ``rect.'' the rectangular window of half-width $w$, ``rounding'' a straight-through rounding of $v/\theta$ to an integer count); other changes (initial decay $\beta_0$, a fraction of neurons without membrane, a learned threshold, no reset, a gain on the input current); and the shape when it differs from \code{pico}: width $d$, expansion $e$, number of blocks $L$, state size $n$, and the rank of a low-rank step-size projection that replaces the full matrix $W_\Delta$.

{\footnotesize
\setlength{\tabcolsep}{4pt}
\begin{longtable}{lllp{30mm}lrcc}
\toprule
Neuron & Output & Surrogate & Other & $d$, $e$, $L$, $n$, rank & Parameters & Val. & Test \\
\midrule
\endhead
\bottomrule
\endfoot
none (SiLU) & real & -- & -- & 96, 3, 4, 8, 8 & 405,220 & 2.099 & 2.373 \\
none (SiLU) & real & -- & -- & 96, 2, 6, 8, 8 & 405,414 & 2.101 & 2.339 \\
none (SiLU) & real & -- & -- & 64, 6, 4, 16, 8 & 412,996 & 2.101 & 2.352 \\
none (SiLU) & real & -- & -- & -- & 413,668 & 2.115 & 2.357 \\
none (SiLU) & real & -- & -- & 96, 4, 3, 8, 8 & 405,123 & 2.121 & 2.365 \\
LIF & $-1, 0, 1$ & rect., $w=2.5$ & $\beta_0 \in [0.05, 0.95]$ & -- & 414,436 & 2.124 & 2.366 \\
threshold & $0, 1$ & f.s., $k=2$ & -- & 64, 6, 4, 16, 8 & 412,996 & 2.129 & 2.374 \\
none (SiLU) & real & -- & -- & 112, 3, 3, 8, 8 & 410,147 & 2.138 & 2.366 \\
none (SiLU) & real & -- & -- & 96, 6, 2, 8, 8 & 405,026 & 2.146 & 2.384 \\
threshold & $0, 1$ & f.s., $k=0.5$ & -- & -- & 413,668 & 2.152 & 2.353 \\
LIF & $0, 1$ & f.s., $k=2$ & $\beta_0 = 0.2$ & -- & 414,436 & 2.158 & 2.369 \\
threshold & $0, 1$ & f.s., $k=1$ & -- & -- & 413,668 & 2.158 & 2.404 \\
threshold & $0, 1$ & f.s., $k=2$ & -- & -- & 413,668 & 2.159 & 2.348 \\
LIF & $0, 1$ & f.s., $k=1$ & $\beta_0 \in [0.05, 0.95]$ & -- & 414,436 & 2.160 & 2.382 \\
threshold & $-1, 0, 1$ & rect., $w=2.5$ & -- & -- & 413,668 & 2.163 & 2.391 \\
LIF & $0, 1$ & rect., $w=1$ & $\beta_0 \in [0.05, 0.95]$ & -- & 414,436 & 2.164 & 2.407 \\
LIF & $0, 1$ & rect., $w=2.5$ & $\beta_0 = 0.5$ & -- & 414,436 & 2.165 & 2.394 \\
LIF & $0, 1$ & rect., $w=2.5$ & $\beta_0 = 0.2$ & -- & 414,436 & 2.166 & 2.386 \\
LIF & $0, 1$ & rect., $w=2.5$ & $\beta_0 \in [0.05, 0.7]$ & -- & 414,436 & 2.167 & 2.382 \\
LIF & $0, 1$ & rect., $w=2.5$ & $\beta_0 \in [0.05, 0.95]$ & 96, 3, 4, 8, 8 & 406,372 & 2.168 & 2.394 \\
LIF & $0, 1$ & rect., $w=2.5$ & $\beta_0 \in [0.05, 0.95]$ & -- & 414,436 & 2.170 & 2.406 \\
threshold & $0, 1$ & rect., $w=2.5$ & -- & 112, 3, 3, 8, 8 & 410,147 & 2.171 & 2.410 \\
threshold & $0, 1$ & f.s., $k=2$ & learned $\theta$ & -- & 414,436 & 2.172 & 2.400 \\
LIF & $0, 1$ & rect., $w=2.5$ & $\beta_0 \in [0.2, 0.95]$ & -- & 414,436 & 2.174 & 2.405 \\
LIF & $0, 1$ & rect., $w=2.5$ & $\beta_0 \in [0.05, 0.99]$ & -- & 414,436 & 2.178 & 2.405 \\
threshold & $0, 1$ & f.s., $k=2$ & -- & 96, 3, 4, 8, 8 & 405,220 & 2.179 & 2.402 \\
threshold & $0, 1$ & f.s., $k=3$ & -- & -- & 413,668 & 2.181 & 2.419 \\
threshold & $0, 1$ & f.s., $k=2$ & -- & 96, 2, 6, 8, 8 & 405,414 & 2.182 & 2.392 \\
LIF & $0, 1$ & f.s., $k=2$ & $\beta_0 = 0.5$ & -- & 414,436 & 2.183 & 2.382 \\
LIF & $0, 1$ & rect., $w=2.5$ & $\beta_0 = 0.7$ & -- & 414,436 & 2.186 & 2.382 \\
LIF & $0, 1$ & f.s., $k=2$ & $\beta_0 \in [0.05, 0.95]$, 50\% no membrane & -- & 414,436 & 2.188 & 2.422 \\
LIF & $0, 1$ & f.s., $k=2$ & $\beta_0 \in [0.05, 0.95]$ & -- & 414,436 & 2.193 & 2.398 \\
threshold & $0, 1$ & rect., $w=5$ & -- & -- & 413,668 & 2.193 & 2.415 \\
LIF & $0, 1$ & rect., $w=2.5$ & $\beta_0 \in [0.5, 0.95]$ & -- & 414,436 & 2.193 & 2.419 \\
LIF & $0, 1$ & rect., $w=2.5$ & -- & 96, 2, 6, 8, 8 & 406,566 & 2.195 & 2.419 \\
threshold & $0, 1$ & rect., $w=2.5$ & -- & -- & 413,668 & 2.197 & 2.399 \\
LIF & $0, 1$ & rect., $w=2.5$ & $\beta_0 \in [0.5, 0.97]$, 50\% no membrane & -- & 414,436 & 2.198 & 2.425 \\
LIF & $0, 1$ & rect., $w=5$ & $\beta_0 \in [0.05, 0.95]$ & -- & 414,436 & 2.198 & 2.395 \\
LIF & $-1, 0, 1$ & rect., $w=2.5$ & -- & -- & 414,436 & 2.199 & 2.393 \\
LIF & $0, 1$ & rect., $w=2.5$ & -- & 96, 3, 4, 8, 8 & 406,372 & 2.199 & 2.425 \\
threshold & $-1, 0, 1$ & f.s., $k=2$ & -- & -- & 413,668 & 2.206 & 2.411 \\
LIF & $0, 1$ & rect., $w=2.5$ & 50\% no membrane & -- & 414,436 & 2.207 & 2.423 \\
LIF & $0, 1$ & rect., $w=2.5$ & -- & 96, 4, 3, 8, 8 & 406,275 & 2.210 & 2.420 \\
LIF & $0, 1$ & rect., $w=2.5$ & 25\% no membrane & -- & 414,436 & 2.211 & 2.417 \\
LIF & $0, 1$ & rect., $w=2.5$ & -- & 112, 3, 3, 8, 8 & 411,155 & 2.225 & 2.439 \\
threshold & $0, 1$ & f.s., $k=5$ & -- & -- & 413,668 & 2.225 & 2.433 \\
leaky & real & -- & -- & -- & 414,436 & 2.226 & 2.463 \\
LIF & $0, 1$ & rect., $w=2.5$ & input $\times 2$ & -- & 414,436 & 2.231 & 2.441 \\
LIF & $0, 1$ & rect., $w=2.5$ & -- & -- & 414,436 & 2.235 & 2.452 \\
LIF & $0, 1$ & rect., $w=1$ & -- & -- & 414,436 & 2.235 & 2.460 \\
LIF & $0, 1$ & rect., $w=2.5$ & -- & 96, 6, 2, 8, 8 & 406,178 & 2.238 & 2.472 \\
LIF & $0, 1$ & rect., $w=1.67$ & -- & -- & 414,436 & 2.239 & 2.447 \\
LIF & $0, 1$ & f.s., $k=0.25$ & -- & -- & 414,436 & 2.240 & 2.477 \\
LIF & $0, 1$ & f.s., $k=0.5$ & -- & -- & 414,436 & 2.243 & 2.448 \\
LIF & $0, 1$ & rect., $w=2.5$ & learned $\theta$ & -- & 415,204 & 2.246 & 2.467 \\
LIF & $0, 1$ & f.s., $k=0.1$ & -- & -- & 414,436 & 2.246 & 2.477 \\
LIF & $0, 1$ & rect., $w=2.5$ & no reset & -- & 414,436 & 2.250 & 2.449 \\
LIF & $0, 1$ & f.s., $k=1$ & -- & -- & 414,436 & 2.255 & 2.464 \\
LIF & $0, 1$ & rect., $w=5$ & -- & -- & 414,436 & 2.257 & 2.439 \\
LIF & $0, 1$ & rect., $w=10$ & -- & -- & 414,436 & 2.271 & 2.468 \\
threshold & $0, 1$ & f.s., $k=10$ & -- & -- & 413,668 & 2.274 & 2.472 \\
LIF & $0, 1$ & f.s., $k=10$ & $\beta_0 = 0.5$ & -- & 414,436 & 2.275 & 2.443 \\
LIF & $0, 1$ & f.s., $k=2$ & -- & -- & 414,436 & 2.282 & 2.485 \\
LIF & $-2..2$ & rounding & -- & -- & 414,436 & 2.286 & 2.507 \\
threshold & $-1, 0, 1$ & f.s., $k=10$ & -- & -- & 413,668 & 2.293 & 2.492 \\
LIF & $0, 1$ & f.s., $k=10$ & -- & 96, 6, 2, 8, 8 & 406,178 & 2.319 & 2.541 \\
LIF & $0..2$ & rounding & -- & -- & 414,436 & 2.322 & 2.543 \\
LIF & $0, 1$ & f.s., $k=10$ & $\beta_0 = 0.7$ & -- & 414,436 & 2.330 & 2.508 \\
LIF & $0, 1$ & f.s., $k=5$ & -- & -- & 414,436 & 2.372 & 2.556 \\
LIF & $0, 1$ & f.s., $k=10$ & -- & 64, 6, 4, 16, 8 & 414,532 & 2.377 & 2.578 \\
LIF & $0..3$ & rounding & -- & -- & 414,436 & 2.380 & 2.577 \\
LIF & $0, 1$ & f.s., $k=10$ & -- & 96, 4, 3, 8, 8 & 406,275 & 2.384 & 2.590 \\
LIF & $0, 1$ & f.s., $k=10$ & -- & 112, 3, 3, 8, 8 & 411,155 & 2.405 & 2.582 \\
LIF & $0..7$ & rounding & -- & -- & 414,436 & 2.410 & 2.612 \\
LIF & $0, 1$ & f.s., $k=10$ & -- & 96, 3, 4, 8, 8 & 406,372 & 2.413 & 2.589 \\
LIF & $-7..7$ & rounding & -- & -- & 414,436 & 2.464 & 2.614 \\
LIF & $-1, 0, 1$ & f.s., $k=10$ & -- & -- & 414,436 & 2.469 & 2.644 \\
LIF & $0, 1$ & f.s., $k=10$ & learned $\theta$ & -- & 415,204 & 2.479 & 2.619 \\
LIF & $0, 1$ & f.s., $k=10$ & -- & -- & 414,436 & 2.498 & 2.633 \\
LIF & $0, 1$ & f.s., $k=10$ & no reset & -- & 414,436 & 2.527 & 2.641 \\
LIF & $0, 1$ & f.s., $k=10$ & -- & 96, 2, 6, 8, 8 & 406,566 & 2.528 & 2.638 \\
LIF & $0, 1$ & f.s., $k=10$ & input $\times 2$ & -- & 414,436 & 2.559 & 2.679 \\
LIF & $0, 1$ & f.s., $k=25$ & -- & -- & 414,436 & 2.567 & 2.706 \\
LIF & $0, 1$ & f.s., $k=10$ & input $\times 4$ & -- & 414,436 & 2.680 & 2.775 \\
\caption{Every variant screened on seed~0, bits per byte, sorted by validation loss.}\label{tab:screen}
\end{longtable}

}

\section{Using the library}
\label{app:usage}

The listing below shows the calls that the experiments rely on: building a model from a preset, a full pass, the same sequence fed byte by byte with the state carried, saving and loading, the inference engine, and, last, the two options of Section~\ref{sec:patch}, which need the patch.

\begin{small}
\begin{verbatim}
import torch
from neuratensor import NeuraTensor, NeuraTensorModel, InferenceEngine

model = NeuraTensor.from_preset("pico", vocab_size=256)   # 414,436 parameters
ids = torch.randint(0, 256, (1, 256))

# one full pass
logits, states, metrics = model(ids)
print(metrics["per_layer_spike_rate"])

# the same sequence, one byte at a time
states, pieces = None, []
with torch.no_grad():
    for t in range(ids.shape[1]):
        out, states, _ = model(ids[:, t:t + 1], states)
        pieces.append(out)
stream_logits = torch.cat(pieces, dim=1)      # compare with logits

# weights on disk: config.json + model.safetensors
model.save_pretrained("my-model")
model = NeuraTensorModel.from_pretrained("my-model")

# inference engine; compile_model=True wraps the model in torch.compile
engine = InferenceEngine(model, device="cpu", compile_model=True)
result = engine.run(ids)                      # logits, states, latency_ms, metrics
stats = engine.benchmark(batch_size=1, seq_length=256, n_iter=60, n_warmup=10)

# with the patch distributed with this report: the two training options
model = NeuraTensor.from_preset("pico", vocab_size=256,
                                surrogate="rectangular", surrogate_width=2.5,
                                beta_init=0.05, beta_init_high=0.95)
\end{verbatim}
\end{small}

From the command line, \code{neuratensor presets} lists the presets, \code{neuratensor benchmark} times a preset on the local machine and \code{neuratensor serve --checkpoint my-model --port 8000} starts the HTTP server.

\section{A sample from the trained model}
\label{app:sample}

The text below was generated by the seed-0 NeuraTensor model of Section~\ref{sec:exp} from the prompt \code{ROMEO:} followed by a line break, sampling 400 bytes at temperature 0.8 with a fixed random seed. Bytes outside printable ASCII, if any, are shown as a question mark. It is included to show what a model at this loss produces; it was not selected among several samples.

\begin{small}
\begin{verbatim}
ROMEO:
And your mist which the ode most on grot,
And thy clans and whom. Our?

QUEEN MARGARET:
Sance, we should and he the pleas with a bread.

ISABELLA:
I was you both dilous to boscast now.
What how thy do't! Saing, thou then to set your wherefunt as thou
shalf the aren no dines to me reglies the torn!

MENENIUS:
A meaded thy just out far thoe shame;
Think, the grave that in the kement prince the fear
\end{verbatim}
\end{small}

\end{document}